\documentclass[journal]{IEEEtran}

\usepackage[T1]{fontenc}
\usepackage[utf8]{inputenc}
\usepackage{cite}
\usepackage{graphicx}
\usepackage{booktabs}
\usepackage{tabularx}
\usepackage{array}
\usepackage{multirow}
\usepackage{makecell}
\usepackage{threeparttable}
\usepackage{amsmath,amssymb}
\usepackage{siunitx}
\usepackage{xcolor}
\usepackage{url}
\usepackage[hidelinks]{hyperref}
\usepackage{enumitem}
\usepackage{tikz}
\usetikzlibrary{arrows.meta,positioning,calc,fit}
\usepackage{balance}
\usepackage{microtype}
\usepackage{comment}

\graphicspath{{./}}
\newcolumntype{Y}{>{\raggedright\arraybackslash}X}
\newcolumntype{P}[1]{>{\raggedright\arraybackslash}p{#1}}
\newcommand{\PHYSIM}{\textsc{Physim}}
\newcommand{\etal}{\textit{et al.}}

\usepackage{fancyhdr}
\fancypagestyle{firstpage}{
  \fancyhf{}
  
  \fancyfoot[C]{\footnotesize This work has been submitted to the IEEE for possible publication. Copyright may be transferred without notice, after which this version may no longer be accessible.}
}

\newif\ifanonymous
\anonymousfalse

\title{From Passive Phantoms to Sensorized Testbeds: Physical Simulators for Robot-Assisted Surgery}

\ifanonymous
\author{Anonymous Authors}
\else
\author{Malak Mansour, Edoardo Fazzari, Abdalla Swikir, and Cesare Stefanini%
\thanks{Malak Mansour [malak.mansour@mbzuai.ac.ae], Edoardo Fazzari, Abdalla Swikir, and Cesare Stefanini are with the Robotics Program, Computational and Mathematical Sciences Department, Mohamed Bin Zayed University of Artificial Intelligence (MBZUAI), Abu Dhabi, UAE.}%
}
\fi

\ifanonymous
\hypersetup{
  pdftitle={From Passive Phantoms to Sensorized Testbeds: Physical Simulators for Robot-Assisted Surgery},
  pdfauthor={},
  pdfsubject={Structured review of physical simulators and sensorized testbeds for robot-assisted surgery},
  pdfkeywords={robot-assisted surgery, physical simulators, sensorized phantoms, surgical training, surgical autonomy}
}
\else
\hypersetup{
  pdftitle={From Passive Phantoms to Sensorized Testbeds: Physical Simulators for Robot-Assisted Surgery},
  pdfauthor={Malak Mansour, Edoardo Fazzari, Abdalla Swikir, and Cesare Stefanini},
  pdfsubject={Structured review of physical simulators and sensorized testbeds for robot-assisted surgery},
  pdfkeywords={robot-assisted surgery, physical simulators, sensorized phantoms, surgical training, surgical autonomy}
}
\fi

\begin{document}
\bstctlcite{IEEEexample:BSTcontrol}
\maketitle
\thispagestyle{firstpage}

\begin{abstract}
Physical simulators for robot-assisted surgery are moving from passive phantoms, which allow practice without onboard skill assessment, toward sensorized testbeds that measure tool-tissue interaction. Recording tissue forces by clinical robots is limited; therefore, these measurements are needed for assessment, feedback, and AI training. No review describes the stages of this transition or what to report at each. We searched PubMed and Semantic Scholar and included 151 studies (2003-2026) using robotic instruments on physical models or tissue. We use three frameworks: five stages for what a platform measures (passive, characterized against tissue, instrumented, sensorized, and data or autonomy testbeds), six evidence levels for what has been shown, and our \PHYSIM{} framework (Purpose and procedure, Haptic response of the material, Yielding organ, Sensorization and signal quality, Interpretability and feedback, Maintenance and reproducibility) for what to report. Two gaps emerged. First, sensors were common in generic tasks but rare in procedure-specific models and missing from patient-specific ones, where procedural risks lie. Second, most sensorized platforms reached low evidence levels; of the 22 studies reporting transfer or patient and economic outcomes, 18 used passive phantoms. Sensorizing procedure-specific models is the clearest next step, and a platform's claims should match its stage and evidence level.
\end{abstract}


\section{Introduction}

\IEEEPARstart{R}{obot-assisted} surgery presents unique simulation challenges. Operators use telemanipulated instruments with magnified endoscopic views and limited tactile feedback~\cite{enayati2016haptics}, requiring training platforms to reproduce anatomy, procedures, and tool–tissue interactions. Physical simulators place real instruments in contact with material, so trainees can cut, suture, manage simulated bleeding, and see the damage that excess force causes~\cite{melnyk2020mechanical}, and they can carry sensors that turn tissue handling into data~\cite{gamberini2024vascular}.

Previous reviews have covered objective skill assessment~\cite{reiley2011objective}, haptics~\cite{enayati2016haptics}, simulation modalities~\cite{rahimi2024training}, synthetic organs~\cite{costello2022review}, and evidence-based training curricula~\cite{seeger2025modalities}. Others have asked whether simulation improves outcomes beyond simulator scores~\cite{howard2025simulation}, how physical and extended-reality training compare~\cite{bickford2025xr}, and whether skills learned on virtual-reality systems transfer~\cite{singh2026vr}. None of these reviews describes how a physical platform moves from a passive phantom to a sensorized testbed, or what should be reported at each stage; that transition is the subject of this review. On a passive phantom, tissue handling can only be judged by an observer. On the other hand, sensorized testbeds measure contact force, traction, or deformation~\cite{kitagawa2005sensory,gamberini2024vascular}. These measurements allow objective assessment, real-time feedback~\cite{abiri2019multimodal}, and reference data for algorithms~\cite{masui2024vision}. In general, clinical robots cannot provide such data because they record video and kinematics but not tissue forces, with the exception of the daVinci 5~\cite{emerson2026effects}, which can provide limited information on net manipulation force. Moving from a passive phantom to a sensorized testbed also adds a requirement at each stage. The material must be characterized (its stiffness, cutting, and suture-holding behavior measured and compared with real tissue) before any measurement on it can be interpreted~\cite{melnyk2020mechanical}. The sensors must be calibrated and must not alter how the model feels or behaves~\cite{gamberini2024vascular}. The metrics must be validated for the intended use: a score that is good enough for feedback during practice may not be reliable enough to decide whether a surgeon can operate on patients~\cite{sweet2010unified}.

We searched PubMed and Semantic Scholar for primary studies in which robotic surgical instruments interacted with a physical model or tissue that was central to the study. Of 4223 records screened, 483 were eligible and 151 (2003--2026) were included after an assessment of their contribution to the review; they cover nine surgical specialties and generic robotic tasks. From each we extracted the specialty, the platform and its material, the measurement method, the transition stage, and the highest evidence level the findings support. The search terms, the flow of records, and every included study with its classification are given in the Supplementary Material. The review is built on three frameworks, each answering one question about a platform: the five stages describe what it can measure (see Section~\ref{sec:transition}), the six \PHYSIM{} domains what its developers should report (see Section~\ref{sec:physim}), and the evidence levels E0--E5 what has been shown about it (see Section~\ref{sec:instruction}). Fidelity, the realism of the platform, is described by five dimensions that are reported within \PHYSIM{}. Section~\ref{sec:phy} reviews the evidence on characterizing and instrumenting phantoms, Section~\ref{sec:instruction} the evidence on using their measurements, including for Artificial Intelligence (AI) and autonomy, and Section~\ref{sec:limitations} sets out a research agenda.

\section{From Passive Phantoms to Sensorized Testbeds}
\label{sec:transition}
\subsection{Definition and Fidelity}
We define a physical simulator as a reproducible platform in which a human-operated or autonomous surgical instrument interacts with a material representation of a task, tissue, anatomy, or physiological event; autonomous instruments are included because sensorized testbeds now also test robots. The material may be harvested tissue~\cite{alemozaffar2014tissue} or synthetic, such as hydrogel cast in printed molds~\cite{melnyk2020mechanical}. Virtual simulators are excluded because their mechanics are computed, but they remain comparators: the da Vinci Skills Simulator~\cite{kelly2012davinci} and RobotiX Mentor~\cite{whittaker2016robotix} set the pattern for face, content, and construct evidence, and ORBIT-Surgical~\cite{yu2024orbit} extends digital simulation to autonomy research.

For a physical simulator, fidelity has five main dimensions: anatomical (geometry and spatial relationships), biomechanical (stiffness, viscoelasticity, fracture, cutting, friction, suture holding), physiological (flow, bleeding, pressure, organ motion), robotic-interaction (workspace, trocar constraints, articulation, camera, clutching), and measurement (whether the sensors capture the variable they claim to without altering how the model feels or behaves). These dimensions can conflict: an embedded sensor improves measurement but may make the material stiffer, and perfusion adds physiology but also maintenance. ``High fidelity'' is therefore not one property: a platform can reproduce anatomy but not tissue mechanics, or the reverse, even among well-tested platforms~\cite{ghazi2021croms,witthaus2020incorporation}. Fidelity should therefore be chosen for the intended use. \PHYSIM{} asks for the dimensions separately: biomechanical fidelity under H, anatomical and physiological fidelity under Y, and measurement fidelity under S (see Section~\ref{sec:physim}). For AI, the same dimensions determine how far data from a phantom differ from data from a patient (see Section~\ref{sec:ai}).

\subsection{How the Field Developed}
Four overlapping lines of work led to the present transition. In the 2000s, force feedback during blunt dissection~\cite{wagner2002blunt} and visual and auditory substitution for suture force~\cite{kitagawa2005sensory} made tool--tissue interaction observable and showed that added force information reduces excessive loading without slowing the task. From about 2011, the Global Evaluative Assessment of Robotic Skills (GEARS)~\cite{goh2012gears}, kinematic metrics~\cite{reiley2011objective}, and the Johns Hopkins University–Intuitive Surgical Gesture and Skill Assessment Working Set (JIGSAWS) benchmark of synchronized video, kinematics, and skill ratings~\cite{gao2014jigsaws} turned performance into evidence of skill, although ratings miss local force events and robot metrics can reward speed over safety. From 2019, hydrogel kidneys reproduced tissue behavior and physiology and were compared mechanically and functionally with tissue~\cite{melnyk2020mechanical}. In parallel, platforms such as the Smart Task Board~\cite{brown2023automated} and a sensorized silicone vessel~\cite{gamberini2024vascular,gamberini2026multisite} combined measurement, feedback, and learning.

\subsection{Stages of the Transition}
\label{subsec:stages}
Table~\ref{tab:stages} summarizes these developments as five stages. Each stage adds a capability and the evidence needed to use it; the stages describe what a platform can measure, not its value, and many platforms combine features of several. A platform's stage is also independent of its evidence level: passive phantoms produced most of the transfer evidence, and most data and autonomy testbeds have only technical evidence. Moving up makes tissue handling observable but costs calibration, synchronization, and maintenance and risks altering how the model behaves, so the decision should follow the platform's purpose.

\begin{figure}[!t]
\centering
\includegraphics[width=\columnwidth]{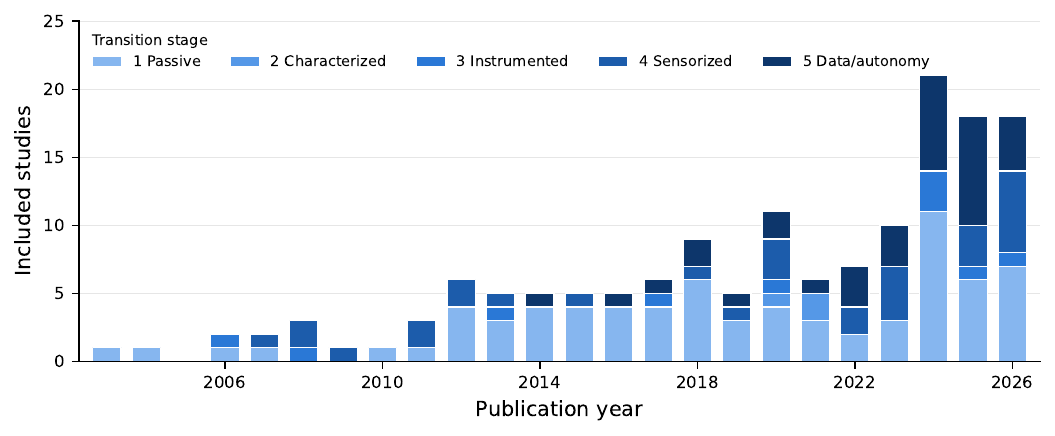}
\caption{Publication years of the 151 included studies, by transition stage. Counts for 2026 cover part of the year.}
\label{fig:timeline}
\end{figure}

Sensing concentrated on generic tasks (see Table~\ref{tab:evidencemap}): 37 of the 51 generic-task studies were at Stages 3--5. Of the 100 procedure-specific studies, 60 were passive. Procedure-specific sensing exists for vesicourethral anastomosis~\cite{takayasu2024traction}, vascular manipulation~\cite{gamberini2024vascular}, kidney manipulation~\cite{masui2024vision}, and lobectomy~\cite{lazar2023lobectomy}, but the transition is least advanced where procedural realism is highest, which is the field's clearest opportunity. Table~\ref{tab:stages} also breaks each stage down by evidence level, and Fig.~\ref{fig:timeline} shows their publication years.

\begin{table}[!t]
\caption{Included Studies by Specialty and Transition Stage}
\label{tab:evidencemap}
\centering
\footnotesize
\begin{tabular}{@{}lrrrrrr@{}}
\toprule
\textbf{Specialty} & \textbf{1} & \textbf{2} & \textbf{3} & \textbf{4} & \textbf{5} & \textbf{Total} \\
\midrule
Urology & 29 & 3 & 2 & 1 & 3 & 38 \\
Gynecology & 5 & -- & -- & 1 & -- & 6 \\
Colorectal & 3 & -- & -- & 2 & 2 & 7 \\
General surgery & 5 & -- & -- & 1 & 6 & 12 \\
Hepato-pancreato-biliary & 4 & -- & -- & -- & 4 & 8 \\
Thoracic & 1 & -- & -- & 4 & -- & 5 \\
Cardiac & 5 & -- & 1 & -- & 1 & 7 \\
Head and neck & 3 & -- & 1 & 2 & 2 & 8 \\
Vascular & -- & -- & 2 & 1 & -- & 3 \\
Multiple specialties & 2 & -- & 1 & -- & -- & 3 \\
Other & 3 & -- & -- & -- & -- & 3 \\
Generic robotic tasks & 14 & -- & 3 & 18 & 16 & 51 \\
\midrule
Total & 74 & 3 & 10 & 30 & 34 & 151 \\
\bottomrule
\end{tabular}
\par\vspace{3mm}
\noindent
\begin{minipage}{0.98\columnwidth}\footnotesize
Stages 1--5 as in Table~\ref{tab:stages}, assigned from titles and abstracts; each study is counted once, at its highest stage; studies covering several specialties are listed under Multiple specialties. Every included study is cited in Fig.~\ref{fig:measurement}.
\end{minipage}
\end{table}

\begin{table*}[!t]
\caption{Stages of the Transition From Passive Phantoms to Sensorized Testbeds}
\label{tab:stages}
\centering
\footnotesize
\begin{tabularx}{\textwidth}{@{}P{0.14\textwidth}rP{0.22\textwidth}P{0.22\textwidth}Y@{}}
\toprule
\textbf{Stage} & \textbf{\makecell[r]{Studies\\(E0/E1/E2/E3/E4/E5)}} & \textbf{What is added} & \textbf{Main evidence needed before use} & \textbf{Examples} \\
\midrule
1. Passive phantom & \makecell[rt]{74\\(1/3/24/28/15/3)} & Material task; observer- or time-based scoring & Task representation and usability (E1) & Pelvic dissection~\cite{melich2018rectal}; tissue-based prostatectomy model~\cite{alemozaffar2014tissue} \\
2. Characterized phantom & \makecell[rt]{3\\(1/0/2/0/0/0)} & Measured mechanics; documented formulation and preparation & Mechanical and functional comparison with tissue (E0) & Hydrogel kidney models~\cite{melnyk2020mechanical,ghazi2021hydrogel} \\
3. Instrumented phantom & \makecell[rt]{10\\(1/0/6/2/1/0)} & Calibrated sensors for force, traction, or deformation & Calibration, uncertainty, and intrusion testing (E0) & Traction-sensing anastomosis model~\cite{takayasu2024traction}; sensorized vessel~\cite{gamberini2024vascular} \\
4. Sensorized testbed with feedback or assessment & \makecell[rt]{30\\(1/0/14/13/2/0)} & Validated metrics; real-time cues or automated scores & Performance assessment (E2); learning and retention for feedback (E3) & Smart Task Board~\cite{brown2023automated}; transoral collision sensing~\cite{mendelsohn2020transoral}; multisite vascular simulator~\cite{gamberini2026multisite} \\
5. Data and autonomy testbed & \makecell[rt]{34\\(26/0/7/0/1/0)} & Synchronized video, kinematics, and reference measurements; shared protocols & Evaluation on held-out conditions; uncertainty and failure testing & Force-estimation testbeds~\cite{masui2024vision,deiturrate2024dafoes}; physical dVRK learning tasks~\cite{kim2025srt} \\
\midrule
All stages & \makecell[rt]{151\\(30/3/53/43/19/3)} & & & \\
\bottomrule
\end{tabularx}
\par\vspace{3mm}
\noindent
\begin{minipage}{0.98\textwidth}\footnotesize
Studies: number of the 151 included studies whose highest stage this is, and in brackets the same studies by their highest evidence level, both assigned from titles and abstracts. Evidence levels refer to Table~\ref{tab:evidence}. Each stage also requires the evidence of the stages below it when its measurements are used.
\end{minipage}
\end{table*}

\section{\PHYSIM{}: A Framework for the Transition}
\label{sec:physim}
\PHYSIM{} is a six-domain framework for developing and reporting physical simulators as they move through the stages (see Table~\ref{tab:physim}). Each domain is reported separately, so that a strength in one, such as realistic anatomy, cannot hide a gap in another, such as an uncalibrated sensor. Existing standards do not cover this: ISO 13485~\cite{iso13485} and ISO/IEC 17025~\cite{iso17025} certify quality management and calibration competence, and reporting guidelines for simulation research~\cite{cheng2016reporting} do not ask for material characterization or sensor integration.

\begin{table*}[!t]
\caption{\PHYSIM{} Framework: What to Report for All Physical Simulators and What to Add for Sensorized Testbeds}
\label{tab:physim}
\centering
\footnotesize
\begin{tabularx}{\textwidth}{@{}P{0.12\textwidth}P{0.18\textwidth}Y P{0.30\textwidth}@{}}
\toprule
\textbf{Domain} & \textbf{Question} & \textbf{All physical simulators} & \textbf{Added for sensorized testbeds} \\
\midrule
\textbf{P}urpose and procedure & What decision, skill, test, or clinical process is the simulator intended to support? & Target users; task/procedure; formative, summative, rehearsal, device, or autonomy use; comparator; primary endpoint & Which quantity must be measured, and how the measurement serves the declared use \\
\textbf{H}aptic response of the material & How does the material respond where the instrument touches it? & Research-built: materials and fabrication; commercial: reference to the product and its version. Both: specimen dimensions; mechanical tests; temperature/hydration; friction/cutting/suture behavior; uncertainty & Mechanical effect of embedded sensors and wiring; comparison with an uninstrumented model \\
\textbf{Y}ielding organ & How is the whole organ built, held in place, and supplied with flow, and what goes wrong in it? & Source imaging; segmentation error; how the organ is fixed and supported (boundary conditions); perfusion pressure/flow; fluid properties; reset and repair protocol & Sensor placement relative to anatomy; physiological signals recorded as outcomes \\
\textbf{S}ensorization and signal quality & What is measured, how, and with what error? & Observer- or time-based measures and their scoring rules & Sensor location; calibration; range; resolution; sampling; synchronization; filtering; drift; saturation; data availability; intrusion analysis \\
\textbf{I}nterpretability and feedback & How does the output change learning or decisions? & Curriculum stage; proficiency rule; rater training; retention/transfer plan & Feedback timing and frequency; validation of automated scores; model inputs, data splits, uncertainty, and interpretability \\
\textbf{M}aintenance and reproducibility & Can another institution build and keep running the same platform? & Variation between institutions and manufacturers; batch effects; consumables; build and reset effort with the conditions that affect it; reuse; cleaning; cost; safety; open files or documentation & Recalibration schedule; sensor replacement; cross-site reference tests; data storage and sharing \\
\bottomrule
\end{tabularx}
\end{table*}

Three considerations underpin the organization of the framework and its domains. First, the purpose is declared before fidelity is discussed, because formative training, summative assessment, rehearsal, device evaluation, and autonomy testing impose different requirements, and the endpoint, the comparator, and the quantity to be measured follow from it. Second, H and Y are separate. H is about the material where the instrument touches it: how stiff it is, how it cuts and tears, and how it holds a suture. Y is about the whole organ: whether it shifts, lifts, or turns as the real one does when retracted, which depends on what holds it in place (vessels, ligaments, and connective tissue, or in a model the mounting and base), not on the material. A well-characterized material can still be cast into the wrong shape or clamped where the real organ is free to move. Third, reproducibility across institutions has rarely been tested: only 10 of the 151 included studies reported data from more than one institution, mostly bench-top curricula~\cite{goh2015multi,stegemann2013fundamental,satava2020proving}, and one characterized~\cite{ghazi2021croms} and one sensorized platform~\cite{gamberini2026multisite} were evaluated at several sites. Before scores from different sites are compared, the sites need to show that their simulators measure alike. We propose a two-step reference test: every site measures the same reference specimen, shipped between sites, with a shared loading protocol, so that any difference lies in the measurement setup; then every site measures a specimen it made itself, so that any further difference lies in fabrication.

Read in order, the domains describe how to move a platform up a stage: declare the purpose and the quantity that must become observable (P); characterize the material and organ behavior that matters before adding sensors (H, Y); add only the sensors needed, calibrate them over the expected range, and check that they do not alter how the model behaves (S); test whether the metric distinguishes performance or relates to injury, and whether feedback based on it improves retained skill (I); and repeat a reference test across specimens and sites before comparing scores (M).

\section{Characterizing and Instrumenting the Phantom}
\label{sec:phy}
This section reviews the evidence for the first four \PHYSIM{} domains: purpose, material, and organ, which take a passive phantom to a characterized one (Stage 2), and sensorization, which takes it on to Stages 3--5.

\subsection{Generic Task Trainers}
Generic trainers, such as instrumented peg transfer~\cite{king2009tactile}, have repeatable geometry and cheap consumables and, when instrumented, produce dense data at low cost. Performance on them shows ability on the assessed task, not competence in a procedure: of the 36 included generic-task studies with human performance data, only 6 tested transfer to another task or to surgery; the rest reported expert--novice discrimination (9) or learning on the task (21). Claims beyond the task need evidence linking it to the target operation~\cite{cook2016validation}. Generic trainers are strongest for early psychomotor learning, feedback experiments, and component testing.

\subsection{Procedure-Specific and Patient-Specific Models}
Which properties matter depends on the user: a trainee needs realistic responses to dissection, traction, needle passage, and suturing, whereas a learning algorithm that works from endoscopic images also needs realistic appearance, and a model that records the interaction pairs each image with a measured force~\cite{masui2024vision} (see Section~\ref{sec:ai}).

A useful model need not copy the whole organ; it must reproduce the access constraints and interactions of the chosen task, as in a pelvic model for rectal dissection~\cite{melich2018rectal}. Procedure-specific models now cover hernia repair~\cite{goncalves2024raws,stransky2026robotic}, pancreatic, biliary, and esophageal anastomoses~\cite{wei2019threedimensional,gu2024optimized,wong2025novel}, myomectomy~\cite{towner2019creation}, and fetoscopic spina bifida repair~\cite{kunpalin2025fetoscopic}; all were passive and reported ratings, times, or group comparisons (E1--E2), so they mark where sensors could be added. Synthetic models reduce animal use~\cite{costello2022review} and give repeatable anatomy from one mold, and their mechanical tests should follow the task: for suturing, the suture tension needed to close and to tear a defect~\cite{melnyk2020mechanical}; for vascular manipulation, tensile tests that also calibrated the deformation sensor~\cite{gamberini2024vascular}.

Patient-specific models reproduce an individual's anatomy for planning and rehearsal, as in imaging-derived silicone and hydrogel kidneys~\cite{vonrundstedt2017silicone,ghazi2021hydrogel}, printed prostate models~\cite{wake2023printed}, and a mesocolic excision phantom whose fluorescent mesocolon shows whether dissection preserved it~\cite{hertz2024developing}. Planning models should be evaluated for anatomical accuracy and whether they changed the plan, rehearsal models also for the mechanics and physiology the task needs, and both for production time and cost, which decide whether the model is ready before the operation.

\subsection{Perfusion, Bleeding, and Adverse Events}
Perfused hydrogel models reproduce bleeding during partial nephrectomy~\cite{melnyk2020mechanical,ghazi2021croms} and during an emergency undocking scenario repeated at six months~\cite{melnyk2022design}, and a pump-driven synthetic model supports hemorrhage practice~\cite{kheshvadjian2024hemorrhage}. Bleeding alone does not show that crisis skills improve, and the perfusion settings and reset procedure should be reported (see Y in Table~\ref{tab:physim}).

\subsection{What Should Be Measured?}
\label{sec:sensing}
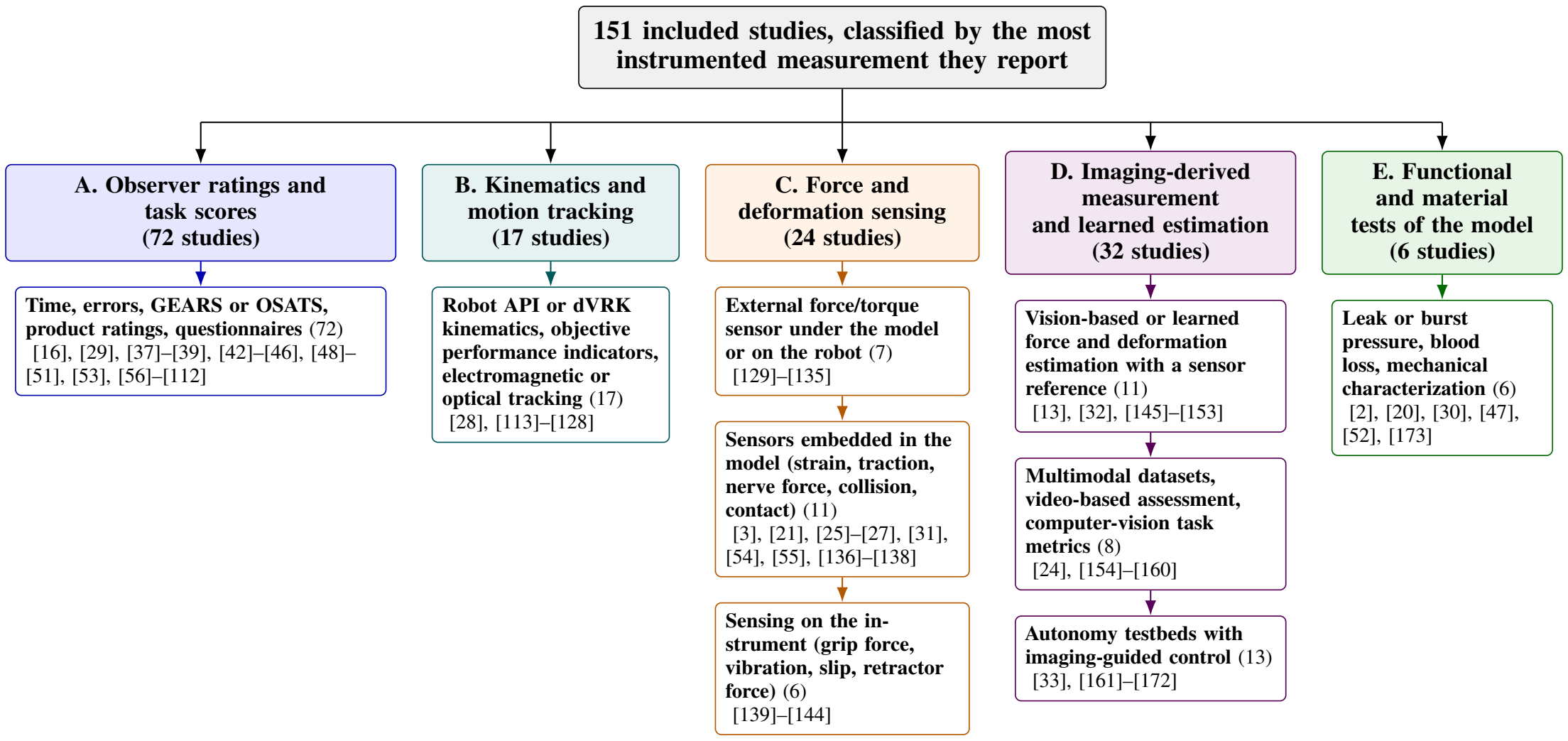
\begin{figure*}[!t]
\centering
\resizebox{0.8\textwidth}{!}{%
\begin{tikzpicture}[
  root/.style={draw, rounded corners=2pt, align=center, font=\small\bfseries, fill=gray!12, inner sep=5pt, minimum height=9mm},
  cat/.style={draw, rounded corners=2pt, align=center, font=\footnotesize\bfseries, inner sep=4pt, minimum height=10mm},
  leaf/.style={draw, rounded corners=2pt, align=left, font=\scriptsize, inner sep=3.5pt, fill=white},
  line/.style={line width=0.5pt},
  arrow/.style={-{Latex[length=1.8mm]}, line width=0.5pt}
]
\node[cat, fill=blue!10, draw=blue!70!black, text width=44mm] (cA) at (23.0mm,0) {A. Observer ratings and\\task scores\\(72 studies)};
\node[leaf, draw=blue!70!black, text width=42mm, below=3mm of cA] (lA0) {\textbf{Time, errors, GEARS or OSATS, product ratings, questionnaires} (72)\\\cite{donias2003porcine,trimlett2004totally,halvorsen2006virtual,jacobs2007impact,lerner2010training,feifer2011randomized,arain2012comprehensive,hung2012validation,jenison2012robotic,kilic2012effect,cho2013virtual,hung2013comparative,stegemann2013fundamental,alemozaffar2014tissue,bric2014proficiency,guseila2014virtual,guseila2014training,goh2015multi,kim2015concurrent,raza2015surgical,whitehurst2015comparison,aghazadeh2016performance,siddiqui2016establishing,sobel2016implementation,valdis2016cardiac,podolsky2017infant,vonrundstedt2017silicone,tam2017biotissue,vargas2017transferability,davila2018robotic,maddox2018printed,melich2018rectal,monda2018development,vonrundstedt2018validation,yu2018development,johnson2019uva,wei2019threedimensional,bendre2020robotic,raison2020virtually,satava2020proving,shee2020vivo,chow2021vivo,olsen2021test,raison2021procedural,schmidt2022development,atroshchenko2023cardiac,campi2023first,wake2023printed,atroshchenko2024examining,ayed2024learning,dossantosalmeidafarinha2024development,goncalves2024raws,gu2024optimized,haque2024competency,hermans2024validation,hertz2024developing,kheshvadjian2024hemorrhage,kunitsky2024creation,rail2024learning,kraftician2025transfer,kunpalin2025fetoscopic,liakos2025european,moran2025inter,sarikaya2025feedback,wong2025novel,dadashian2026training,hansen2026dyad,hays2026impact,nunezrocha2026decay,puliatti2026randomised,romano2026comparative,stransky2026robotic}};
\draw[arrow, draw=blue!70!black] (cA.south) -- (lA0.north);
\node[cat, fill=teal!10, draw=teal!70!black, text width=28mm] (cB) at (65.0mm,0) {B. Kinematics and\\motion tracking\\(17 studies)};
\node[leaf, draw=teal!70!black, text width=26mm, below=3mm of cB] (lB0) {\textbf{Robot API or dVRK kinematics, objective performance indicators, electromagnetic or optical tracking} (17)\\\cite{narazaki2007objective,judkins2008enhanced,judkins2008objective,judkins2009electromyographic,jonsson2011promis,mcdonough2011initial,curry2012objective,tausch2012content,vallabhajosula2013skills,jarc2015face,chen2022robot,lazar2023lobectomy,oh2023comparison,oh2023differences,choksi2025standardizing,murillo2026integrating,rowland2026design}};
\draw[arrow, draw=teal!70!black] (cB.south) -- (lB0.north);
\node[cat, fill=orange!10, draw=orange!70!black, text width=30mm] (cC) at (100.0mm,0) {C. Force and\\deformation sensing\\(24 studies)};
\node[leaf, draw=orange!70!black, text width=28mm, below=3mm of cC] (lC0) {\textbf{External force/torque sensor under the model or on the robot} (7)\\\cite{currie2013evaluating,oh2018material,bahar2019surgeon,chua2020task,machaca2022wrist,vonbechtolsheim2024development,sharon2025augmenting}};
\draw[arrow, draw=orange!70!black] (cC.south) -- (lC0.north);
\node[leaf, draw=orange!70!black, text width=28mm, below=3mm of lC0] (lC1) {\textbf{Sensors embedded in the model (strain, traction, nerve force, collision, contact)} (11)\\\cite{aizuddin2006sensor,solis2008sensor,brown2017contact,mendelsohn2020transoral,witthaus2020incorporation,brown2023automated,schuler2023predicting,gamberini2024vascular,takayasu2024traction,gamberini2026multisite,mazzotta2026preliminary}};
\draw[arrow, draw=orange!70!black] (lC0.south) -- (lC1.north);
\node[leaf, draw=orange!70!black, text width=28mm, below=3mm of lC1] (lC2) {\textbf{Sensing on the instrument (grip force, vibration, slip, retractor force)} (6)\\\cite{bur2017evaluation,waters2022utilising,zhu2022robot,gomez2025simulation,nakashima2025vivo,moore2026motor}};
\draw[arrow, draw=orange!70!black] (lC1.south) -- (lC2.north);
\node[cat, fill=violet!10, draw=violet!70!black, text width=32mm] (cD) at (137.0mm,0) {D. Imaging-derived measurement\\and learned estimation\\(32 studies)};
\node[leaf, draw=violet!70!black, text width=30mm, below=3mm of cD] (lD0) {\textbf{Vision-based or learned force and deformation estimation with a sensor reference} (11)\\\cite{gao2018learning,haouchine2018vision,chua2021force,tran2020deep,tagliabue2021data,neidhardt2023optical,deiturrate2024dafoes,masui2024vision,sabique2024stereovision,khan2025development,le2026shared}};
\draw[arrow, draw=violet!70!black] (cD.south) -- (lD0.north);
\node[leaf, draw=violet!70!black, text width=30mm, below=3mm of lD0] (lD1) {\textbf{Multimodal datasets, video-based assessment, computer-vision task metrics} (8)\\\cite{gao2014jigsaws,setti2019multirobots,oh2024comprehensive,atroshchenko2025artificial,hashemi2025video,hansen2026imitatecholec,spagnulo2026precision,zhou2026surgsync}};
\draw[arrow, draw=violet!70!black] (lD0.south) -- (lD1.north);
\node[leaf, draw=violet!70!black, text width=30mm, below=3mm of lD1] (lD2) {\textbf{Autonomy testbeds with imaging-guided control} (13)\\\cite{shademan2016supervised,saeidi2022autonomous,ge2024enhancing,hu2024occlusion,marahrens2024ultrasound,ou2024autonomous,kim2025srt,lee2025vaisi,long2025surgical,shi2025safety,zbinden2026cosmos,arusi2026bowel,mazza2026supervised}};
\draw[arrow, draw=violet!70!black] (lD1.south) -- (lD2.north);
\node[cat, fill=green!60!black!10, draw=green!60!black!70!black, text width=26mm] (cE) at (172.0mm,0) {E. Functional and material\\tests of the model\\(6 studies)};
\node[leaf, draw=green!60!black!70!black, text width=24mm, below=3mm of cE] (lE0) {\textbf{Leak or burst pressure, blood loss, mechanical characterization} (6)\\\cite{busch2019objective,towner2019creation,melnyk2020mechanical,ghazi2021hydrogel,ghazi2021croms,melnyk2022design}};
\draw[arrow, draw=green!60!black!70!black] (cE.south) -- (lE0.north);
\node[root, above=9mm of cC] (root) {151 included studies, classified by the most\\instrumented measurement they report};
\draw[line] (root.south) -- ++(0,-4mm) coordinate (bus);
\draw[line] (bus -| cA.north) -- (bus -| cE.north);
\draw[arrow] (bus -| cA.north) -- (cA.north);
\draw[arrow] (bus -| cB.north) -- (cB.north);
\draw[arrow] (bus -| cC.north) -- (cC.north);
\draw[arrow] (bus -| cD.north) -- (cD.north);
\draw[arrow] (bus -| cE.north) -- (cE.north);
\end{tikzpicture}%
}
\caption{The 151 included studies classified by what their platform measured. Each study is placed once, under the most instrumented measurement it reported; studies that also used observer ratings or task scores are not repeated under A. Reference numbers refer to the bibliography; Supplementary Table S-III gives the classification of each study. Groups A and E are passive or characterized phantoms (Stages 1--2), except the Stage 4 anastomosis pressure test in E \cite{busch2019objective}; B and C are instrumented and sensorized testbeds (Stages 3--4), and D consists almost entirely of data and autonomy testbeds (Stage 5).}
\label{fig:measurement}
\end{figure*}

Robot kinematics describe instrument motion; added sensors measure what the instrument does to the material, such as contact force, traction, and deformation~\cite{aizuddin2006sensor,solis2008sensor,king2009tactile,takayasu2024traction,gamberini2024vascular}. Fig.~\ref{fig:measurement} classifies the 151 included studies by the most instrumented measurement they reported. Most relied on observer ratings or task scores (72) or on kinematics (17); only 24 measured force or deformation directly. Measurements derived from images or learned estimators (32) came almost entirely from data and autonomy testbeds. Embedded sensors are where sensorization has reached procedure-specific work: 7 of those 11 studies concern a specific procedure, whereas 6 of the 7 external-sensor studies use generic tasks.

Kinematics and video already carry information about tissue handling: motion measures during robotic lobectomy on perfused porcine lungs were associated with bleeding events~\cite{lazar2023lobectomy} and correlated with GEARS ratings~\cite{oh2023comparison}, robot-recorded indicators improved with dry-lab practice~\cite{choksi2025standardizing}, and suture placement measured from images was compared with burst pressure on porcine rectum~\cite{spagnulo2026precision}. Added sensing is only worth the cost if it is calibrated and provides unique data—like force, deformation, or estimator validation—that existing recordings cannot capture, a standard most training studies fail to report (see Section~\ref{subsec:sensor-validity}). The measurement should also match the claim: operator behavior, material response, and task outcome are distinct targets, and a force value alone does not show that handling was safe unless a mechanical test, such as the suture tension at which a closure fails~\cite{melnyk2020mechanical}, links it to the outcome.

\subsection{Sensorizing Procedure-Specific and Patient-Specific Models}
\label{subsec:sensorize-procedure}
Of the 100 procedure-specific studies, 37 reached Stages 3--5, mostly through kinematics, video, or instrumented tools. Sensors built into the anatomy were reported for five platforms: force sensors on the neurovascular bundle of a hydrogel prostatectomy model~\cite{witthaus2020incorporation,schuler2023predicting}, urethral traction in an anastomosis model~\cite{takayasu2024traction}, strain in a silicone vessel~\cite{gamberini2024vascular,gamberini2026multisite}, collision sensing in a transoral platform~\cite{mendelsohn2020transoral}, and pressure testing of an artificial intestinal anastomosis~\cite{busch2019objective}. The prostatectomy model was the only sensorized model built from patient imaging, and it used one patient's anatomy for all participants~\cite{witthaus2020incorporation}; no model made to rehearse an individual patient's operation carried sensors~\cite{vonrundstedt2017silicone,maddox2018printed,ghazi2021hydrogel,wake2023printed}. Such sensors measure a risk an observer cannot see: experts applied lower force to the neurovascular bundle than novices~\cite{witthaus2020incorporation}, the same data later predicted surgeon caseload~\cite{schuler2023predicting}, and collisions above 5~N were associated with lower GEARS scores and reduced by real-time alerts~\cite{mendelsohn2020transoral}. Because a sensor must sit inside cast or printed anatomy without changing its mechanics, and single-use or patient-specific models would need a calibrated sensor in every copy, we recommend a reusable base holding a replaceable anatomical part~\cite{machaca2022ros} and, for single-use models, outcome tests without electronics, such as leak pressure~\cite{busch2019objective}, margin status~\cite{witthaus2020incorporation}, or a fluorescent marker of damage~\cite{hertz2024developing}.

\subsection{Sensor Validity and Measurement Intrusion}
\label{subsec:sensor-validity}
We checked the 28 included sensorized or instrumented studies with accessible full text. Of the 14 training-oriented studies (Stages 3--4), 10 gave no calibration or accuracy statement; of the 14 data or autonomy studies (Stage 5), 11 validated their measurement against a reference sensor or tracker. Of the 12 studies that used a commercial sensor, 11 named only the manufacturer and model, one quoted a specification value~\cite{oh2018material}, and none cited a calibration record of the kind ISO/IEC 17025~\cite{iso17025} requires. Even a complete record does not show that the assembled platform suits its task, which needs the checks listed under S in Table~\ref{tab:physim}; the sensorized vessel, with a soft sensor matched to the vessel material and hysteresis and relaxation reported with the calibration, is an example~\cite{gamberini2024vascular}. Where integration may affect the task, the sensorized model should be compared with an otherwise identical uninstrumented one.

\section{Using the Measurements: Assessment, Feedback, Transfer, and AI}
\label{sec:instruction}
\subsection{Validity and the Evidence Ladder}
\label{subsec:validity}
Face, content, and construct validity have been widely reported for robotic platforms and physical models~\cite{goh2012gears,kelly2012davinci,alemozaffar2014tissue,whittaker2016robotix}, but validity is an argument for a particular interpretation and use of scores, not a property of a simulator~\cite{cook2016validation}: experts scoring higher than beginners may reflect familiarity with the robot rather than the procedure, and expert motion on a training task differs from expert motion during surgery~\cite{judkins2008objective}. Expert definitions also differ, by caseload~\cite{ghazi2021croms} or by years as primary operator~\cite{gamberini2026multisite}; defining experts by clinical experience and reporting the definition lets benchmarks be reused, as when 33 experts set the standard for 123 trainees~\cite{satava2020proving}. Before a score decides whether a trainee passes, two trained assessors should score anonymized recordings independently, and the pass/fail threshold should be tested in a separate cohort, so that a fast time cannot compensate for a torn vessel.

A graded outcome framework already exists for translational simulation research~\cite{mcgaghie2012translational}. Our ladder (Table~\ref{tab:evidence}) adds a technical level (E0), because a platform must establish what it measures before learning outcomes can be interpreted, and a separate level for performance assessment (E2), the most common evidence for physical simulators but not evidence of learning. A study must provide evidence for the claims it makes, not reach every level.

\begin{table*}[!t]
\caption{Evidence Ladder: What Different Types of Evidence Can Support}
\label{tab:evidence}
\centering
\footnotesize
\begin{tabularx}{\textwidth}{@{}P{0.07\textwidth}P{0.19\textwidth}P{0.27\textwidth}Y@{}}
\toprule
\textbf{Level} & \textbf{Focus} & \textbf{Evidence needed} & \textbf{Claims and limits} \\
\midrule
E0 & Technical performance & Geometry, material properties, sensor accuracy, repeatability, operating range, failure modes & Technical claims; no evidence of training benefit. \\
E1 & Usability and task representation & User evaluations; checks of relevant anatomy and interactions & Feasibility, face and content validity; no evidence of learning or transfer. \\
E2 & Performance assessment & Predefined metrics, comparison groups, repeated trials, uncertainty estimates & Performance differences or agreement with another assessment; pass/fail thresholds need separate justification. \\
E3 & Learning and retention & Repeated assessments and delayed testing without temporary feedback cues & Retained skill gains; improvement within one session is insufficient. \\
E4 & Transfer to another setting & Assessment on a different task, material, biological model, or clinical workflow & Transfer to the tested setting; clinical transfer requires clinical assessment. \\
E5 & Patient benefit and value & Controlled clinical outcomes, safety monitoring, economic analysis & Patient outcomes and cost-effectiveness; attribution to simulation requires control of other influences. \\
\bottomrule
\end{tabularx}
\end{table*}

\subsection{Evidence Currently Available}
\label{subsec:clinical-evidence}
Most studies stopped at performance assessment or learning (E2--E3, 96 of 151); 19 reported transfer and 3 patient or economic outcomes (see Table~\ref{tab:stages}), more than in the literature as a whole because the relevance criteria favoured these outcomes. Outcomes at E3 or above were reported by 46 of the 77 passive or characterized phantom studies but by only 19 of the 74 studies at Stages 3--5, so sensorized platforms have been tested mainly for what they measure and whom they distinguish; one exception used measured force as the primary outcome of a randomized trial and found comparable improvement after virtual or robot training~\cite{vonbechtolsheim2024development}.

Assessment evidence is task dependent: of three porcine cardiac tasks scored with time and modified GEARS, two supported assessment and one did not~\cite{atroshchenko2023cardiac}. Training studies mostly report post-training performance rather than retention~\cite{valdis2016cardiac,tam2017biotissue}. Where retention was tested, on bench-top and biotissue tasks, performance decayed within weeks to months without practice and was maintained by brief regular sessions or by practice beyond proficiency~\cite{jenison2012robotic,guseila2014training,nunezrocha2026decay}.

Transfer studies used animal, cadaver, or tissue models or the operating room as the receiving setting. Several trained participants on virtual simulators and used a physical or animal task only as the test~\cite{bric2014proficiency,stegemann2013fundamental,cho2013virtual,kim2015concurrent,vargas2017transferability,raison2021procedural,hansen2026dyad}; others compared physical with virtual or hybrid training~\cite{whitehurst2015comparison,feifer2011randomized}; the largest, a single-blinded randomized trial at 12 institutions, found that trainees who followed the Fundamentals of Robotic Surgery curriculum outperformed controls on an avian tissue test~\cite{satava2020proving}. Only one study trained participants on a sensorized platform: surgeons trained on a sensorized vascular simulator scored higher on GEARS than controls during in vivo porcine dissection, without randomization~\cite{mazzotta2026preliminary}. Operating room studies were correlational or uncontrolled~\cite{aghazadeh2016performance,kraftician2025transfer,kilic2012effect,trimlett2004totally}, except one randomized study, in which vibration feedback in the dry lab lowered reported workload, but not performance, during live sleeve gastrectomies~\cite{gomez2025simulation}.

Patient benefit remains a separate claim. Rehearsal on patient-specific kidney models is feasible~\cite{vonrundstedt2017silicone}, but the lower positive margin rate with printed prostate models~\cite{wake2023printed} and the comparison of seven rehearsed cases with a database~\cite{maddox2018printed} are open to selection, confounding, and learning over time, which the Idea, Development, Exploration, Assessment, and Long-term study (IDEAL) framework~\cite{mcculloch2009ideal} addresses through prespecified selection, consecutive reporting, and adjustment for case complexity and learning curve. Rehearsal studies should test on unfamiliar, difficulty-matched cases after a delay~\cite{soderstrom2015learning}. The only economic analysis found that proficiency-based training on an anastomosis model cost more per trainee than conventional training for small groups but less beyond about 25 trainees~\cite{puliatti2026randomised}, and reviews of general-surgery simulation~\cite{howard2025simulation} and virtual-reality transfer~\cite{singh2026vr} describe the same limited evidence for patient outcomes. Of the 22 studies that reported transfer or patient or economic outcomes, 18 used passive phantoms; the other four were the sensorized vascular simulator~\cite{mazzotta2026preliminary}, the vibration-feedback trial~\cite{gomez2025simulation}, a kinematics comparison of training and surgery~\cite{judkins2008objective}, and a semi-autonomous system tested in ex vivo tissue before live animals~\cite{arusi2026bowel}. Evidence that sensorized platforms cause lasting improvements in clinical care is therefore almost absent.

\subsection{Choosing the Simulator for the Skill}
Reviews of modalities~\cite{rahimi2024training,seeger2025modalities} and guidance on simulation-based assessment~\cite{sweet2010unified} recommend defining the intended outcome and breaking the task into component skills. Table~\ref{tab:skills} leads from the target skill to a task and model, drawing on the basic robotic skills curriculum~\cite{smith2014fundamentals}. Mastering peg transfer only proves basic object manipulation, so trainees must progress to deformable tissue models, procedure-specific tasks, and finally supervised clinical work before claiming broader competence or taking on clinical responsibility~\cite{cook2016validation}. On patient-specific models~\cite{vonrundstedt2017silicone}, benchmarking should use copies of the same case, because lesion size, location, and access change difficulty. For robotic policies (see last row of Table~\ref{tab:skills}), imitation learning on physical tasks~\cite{kim2025srt} and reviews of collaborative autonomy~\cite{colan2025collaboration} motivate tests under varied physical conditions, including failure recovery and human intervention.

\begin{table*}[!t]
\caption{Skill Progression and Suitable Simulator Classes}
\label{tab:skills}
\centering
\footnotesize
\begin{tabularx}{\textwidth}{@{}P{0.16\textwidth}P{0.27\textwidth}P{0.25\textwidth}Y@{}}
\toprule
\textbf{Skill or application} & \textbf{Representative practice targets} & \textbf{Suitable platforms and examples} & \textbf{Suggested assessment outcomes} \\
\midrule
Elementary console orientation & Camera control, clutching, motion scaling, instrument awareness, workspace limits & Virtual console trainers~\cite{kelly2012davinci}; physical drills from the Fundamentals of Robotic Surgery (FRS) curriculum~\cite{smith2014fundamentals} & Time, path length, collisions, camera centering, safe instrument range \\
Basic bimanual control & Depth perception, hand--eye coordination, wrist articulation, object transfer, precision targeting & Instrumented peg-transfer tasks~\cite{king2009tactile}; Smart Task Board~\cite{brown2023automated} & Coordination, dropped objects, grasping force, time, observer or predicted skill ratings \\
Tissue-handling fundamentals & Grasping, traction-countertraction, dissection, force control, avoidance of tearing or crush injury & Porcine dissection tasks~\cite{wagner2002blunt}; sensorized silicone vessels~\cite{gamberini2024vascular} & Force, strain, visible damage, deformation recovery, handling errors \\
Needle, suture, and knot control & Needle driving, bite placement, suture tensioning, knot tying, anastomotic spacing & Instrumented suturing tasks~\cite{kitagawa2005sensory}; anastomosis models with urethral traction sensing~\cite{takayasu2024traction} & Needle angle, bite spacing, leakage, knot security, suture tension, tissue traction \\
Procedure-specific sequencing & Exposure, plane development, vessel control, resection, reconstruction, step order & Tissue-based prostatectomy models~\cite{alemozaffar2014tissue}; biotissue anastomosis drills in pancreatic surgery curricula~\cite{tam2017biotissue} & Step completion, procedural errors, tissue outcomes, technical ratings \\
Patient-specific rehearsal & Case anatomy, vascular variants, resection and reconstruction planning, anticipated difficulty & Imaging-derived silicone renal models~\cite{vonrundstedt2017silicone}; printed prostate planning models~\cite{wake2023printed} & Anatomical accuracy, planning changes, rehearsal decisions, operative-process outcomes \\
Crisis and team performance & Bleeding response, communication, role allocation, escalation, recovery after error & Perfused acute-hemorrhage scenarios~\cite{kheshvadjian2024hemorrhage} & Time to control bleeding, blood loss surrogate, communication, supervisor intervention, recovery \\
Robot learning and shared control & Robot perception, tissue manipulation, needle handling, handoff, failure recovery & Physical dVRK learning tasks~\cite{kim2025srt}; collaborative testbeds discussed in human--robot interaction research~\cite{colan2025collaboration} & Success rate, damage, contact loads, intervention rate, performance under changed conditions \\
\bottomrule
\end{tabularx}
\vspace{1mm}
\end{table*}

\subsection{Feedback to Trainees: Guidance Versus Learning}
\label{subsec:feedback-assessment}
A proficiency-based program needs a progression rule, such as the structured tasks and GEARS standard of Olsen \etal{}~\cite{olsen2021test}, that names the skills and critical errors before the score is chosen and requires consistent performance across trials. Feedback must then be judged by what persists. Visual and auditory~\cite{kitagawa2005sensory}, tactile~\cite{king2009tactile}, and multimodal~\cite{abiri2019multimodal} cues lower applied force while present, but in motor learning frequent guidance produced poorer retention than less frequent guidance~\cite{winstein1994guidance}, so improvement while the cue is available must be separated from improvement that persists. Two studies tested retention two weeks after augmented visual feedback~\cite{judkins2008enhanced,vallabhajosula2013skills}, whereas recent studies reported lower force with feedback on ex vivo tissue~\cite{moore2026motor} and a bench-top task~\cite{machaca2022wrist} without a test after removal; of the 12 included feedback studies, 6 included one. A force warning that prevents suture breakage is useful as assistance, but a training system needs evidence of force control without it. Content matters as well: predicted GEARS scores from force, acceleration, and time agreed well with raters~\cite{brown2017contact}, but trainees given these scores after each trial, without advice on how to improve, did not improve faster than controls~\cite{brown2023automated}, whereas surgeon annotations addressed specific actions~\cite{sarikaya2025feedback}. Performance should be assessed during training and at a delayed test without feedback, with feedback frequency, timing, and form reported.

\subsection{Transfer from Phantom Training to Clinical Tasks}
\label{subsec:transfer-design}
Transfer can only be assessed against a predefined receiving task, since the choice of task determines what can be concluded about the benefits of training. An unfamiliar phantom, a biological model, and a supervised clinical step represent different levels of transfer. Selecting the receiving task only after training risks attributing improvements to training based on outcomes that may simply correlate with prior experience. Of the 19 included transfer studies, 14 specified the receiving task in advance, ranging from console tasks~\cite{cho2013virtual,stegemann2013fundamental} and an avian tissue test~\cite{satava2020proving} to live porcine procedures~\cite{whitehurst2015comparison,vargas2017transferability,mazzotta2026preliminary}, cadaveric prostatectomy steps~\cite{raison2021procedural}, and live operations~\cite{gomez2025simulation}. The remaining 5 inferred transfer afterwards from correlations~\cite{aghazadeh2016performance,kraftician2025transfer} or first clinical cases~\cite{judkins2008objective,kilic2012effect,vonrundstedt2017silicone}, where prior experience can produce the observed association as readily as training. Comparisons of physical and virtual practice~\cite{bickford2025xr} are similarly limited to the tasks and learners studied.

For a causal comparison, IDEAL~\cite{mcculloch2009ideal} favors randomizing usual training against the same curriculum supplemented with the physical-simulator module. To isolate the simulator’s impact, studies should provide equal practice time to the comparison group, prespecify a single primary outcome, and conduct baseline, post-training, and delayed assessments without temporary cues. Anastomosis offers a specific transfer pathway to investigate. Improvements in needle placement and tension control during model practice should translate into fewer tissue tears or corrective stitches during supervised operating room suturing~\cite{kraftician2025transfer}.

\subsection{Sensorized Testbeds for AI, Autonomy, and Human--Robot Collaboration}
\label{sec:ai}
Digital simulators generate state-labeled data and support reinforcement or imitation learning at low cost~\cite{yu2024orbit}; physical testbeds add real optics, actuator noise, latency, friction, contact, and material damage, and so sit between digital simulation and animal or clinical evaluation. They also pair each visible action with a calibrated measurement, as in laparoscopic images of porcine kidneys recorded with force from sensor-equipped forceps and used to train and test a vision-based force estimator~\cite{masui2024vision}; here ``ground truth'' means a measured reference with documented calibration and uncertainty, not an error-free value. Physical tasks have been the end point for autonomy, from imitation learning on dVRK tasks~\cite{kim2025srt} and supervised autonomous anastomosis~\cite{shademan2016supervised,saeidi2022autonomous} to large ex vivo datasets~\cite{oh2024comprehensive,hansen2026imitatecholec} and world models that still need physical checks for each new task~\cite{zbinden2026cosmos}, and reviews of human--robot collaboration call for safe preclinical testbeds for shared control~\cite{colan2025collaboration}.

\subsubsection{Benchmark Design}
A shared protocol should record the robot, instruments, settings, material batch, starting conditions, and reset procedure, test the task under a baseline and specified changes in stiffness, geometry, or visibility, and report completion, contact loads, damage, recovery, and human intervention. Data splits must prevent leakage across participants, trials, phantoms, and sites; the leave-one-supertrial-out split of JIGSAWS~\cite{gao2014jigsaws}, for example, keeps the same eight surgeons in training and testing. Models that combine video and kinematics should also be tested with one input missing or corrupted.

\subsubsection{Phantom-to-Patient Gap and Uncertainty}
A policy or force estimator may learn properties of one phantom that differ from tissue. Vision-based force estimators failed on unseen tools, materials, or viewpoints~\cite{chua2021force}, errors of about 1~N or more remained on ex vivo tissue~\cite{gao2018learning,tran2020deep}, and generalization improved when data from several soft materials were mixed~\cite{deiturrate2024dafoes} or local elasticity was supplied~\cite{neidhardt2023optical}. Robotic policies have helped bridge the gap from simulation to physical models~\cite{ou2024autonomous,long2025surgical}, from phantoms to ex vivo bowel~\cite{mazza2026supervised}, and from ex vivo bowel and a cadaver to live pigs~\cite{arusi2026bowel}. Training sets should therefore include characterized materials spanning the intended stiffness range, and the gap can be measured directly by recording the same interaction in a characterized phantom and in ex vivo tissue~\cite{neidhardt2023optical} or in biological training models such as perfused porcine lungs~\cite{lazar2023lobectomy}. Uncertainty should be estimated whenever a prediction informs a surgical decision, as in ensemble suturing policies that hand control back when uncertainty is high~\cite{fazzari2026reinforcement}, and checked on held-out tissue: predicted ranges should contain the measured force at the stated rate, and uncertainty should rise on unfamiliar inputs.

\section{Research Agenda}
\label{sec:limitations}
\begin{enumerate}[leftmargin=*]
    \item \textbf{Shared reference tests for materials.}\label{ag:reference} Few studies characterized their phantom (see Table~\ref{tab:stages}), so ``tissue-like'' cannot be compared between studies. Shared tests that follow the task are needed, as in the hydrogel kidney tests~\cite{melnyk2020mechanical}; for suturing, for example, suture pull-out force measured in phantom and tissue under the same conditions.
    \item \textbf{Sensors in the structure at risk.}\label{ag:sensors} Procedure-specific and patient-specific models are mostly passive (see Section~\ref{subsec:sensorize-procedure}), so the loads that cause procedural injury are the least measured. Sensors should be placed in the structure at risk, such as the neurovascular bundle, the ureter, or a vessel next to a tumor, and rehearsal with and without them compared.
    \item \textbf{Reproducible measurement chains.}\label{ag:modular} Few studies reported calibration or accuracy (see Section~\ref{subsec:sensor-validity}). A sensorized tissue module should be published with its fixture, bill of materials, calibration routine, firmware, and example recordings~\cite{machaca2022ros}, and an independent group should repeat a predefined loading test on it.
    \item \textbf{Multisite builds.}\label{ag:multisite} Multisite studies usually ship one institution's simulator to the other sites, which tests whether scores agree but not whether the simulator can be built elsewhere. Where possible, one site should build the simulator from shared files and repeat the reference test of the M domain (see Section~\ref{sec:physim}).
    \item \textbf{Injury thresholds.}\label{ag:injury} Lower force under feedback (see Section~\ref{subsec:feedback-assessment}) has not been linked to injury, so warning limits rest on convention. Controlled loads applied to specimens, with damage assessed blind to the load, would give thresholds to test before they are used in training.
    \item \textbf{Transfer and cost of sensorized training.}\label{ag:cost} Few sensorized platforms have reached a transfer study and none an economic analysis (see Section~\ref{subsec:clinical-evidence}). Transfer studies (see Section~\ref{subsec:transfer-design}) should also record equipment, consumables, staff and robot time, and maintenance, and report the added cost per trainee who reaches the standard~\cite{mcculloch2009ideal}.
    \item \textbf{Fault testing for autonomy.}\label{ag:safety} Behavior under faults is rarely reported for autonomous systems tested on phantoms (see Section~\ref{sec:ai}). A predefined set of faults, such as partial occlusion, a missing force signal, or communication delay, should be tested on physical tasks~\cite{kim2025srt}, recording whether the robot stops or requests user action and whether override succeeds, with failed trials kept.
\end{enumerate}

\section{Conclusion}
Physical simulators for robot-assisted surgery are moving from passive practice artifacts to sensorized testbeds. Across the 151 included studies, sensors were common on generic tasks and rare on procedure-specific models, and evidence of transfer and patient or economic outcomes came mainly from passive phantoms. Sensorizing procedure-specific and patient-specific models is the clearest opportunity, because it lets assessment, feedback, and rehearsal address procedural risks that generic tasks cannot represent. The \PHYSIM{} framework proposed here defines what should be reported at each stage, the level of evidence that can be claimed based on the study design, and how the claims made for a platform should align with both.

% \ifanonymous
% % Acknowledgments intentionally omitted for double-anonymous review.
% \else
% \section*{Acknowledgment}
% The authors thank [contributors who do not meet authorship criteria].

% \section*{Funding}
% This work was supported by [funding body and grant number].

% \section*{Conflict of Interest}
% The authors declare [no competing interests / relevant competing interests].
% \fi

\balance
\bibliographystyle{IEEEtran}
\bibliography{references}

\begin{thebibliography}{100}
\providecommand{\url}[1]{#1}
\csname url@samestyle\endcsname
\providecommand{\newblock}{\relax}
\providecommand{\bibinfo}[2]{#2}
\providecommand{\BIBentrySTDinterwordspacing}{\spaceskip=0pt\relax}
\providecommand{\BIBentryALTinterwordstretchfactor}{4}
\providecommand{\BIBentryALTinterwordspacing}{\spaceskip=\fontdimen2\font plus
\BIBentryALTinterwordstretchfactor\fontdimen3\font minus \fontdimen4\font\relax}
\providecommand{\BIBforeignlanguage}[2]{{%
\expandafter\ifx\csname l@#1\endcsname\relax
\typeout{** WARNING: IEEEtran.bst: No hyphenation pattern has been}%
\typeout{** loaded for the language `#1'. Using the pattern for}%
\typeout{** the default language instead.}%
\else
\language=\csname l@#1\endcsname
\fi
#2}}
\providecommand{\BIBdecl}{\relax}
\BIBdecl

\bibitem{enayati2016haptics}
N.~Enayati, E.~D. Momi, and G.~Ferrigno, ``{Haptics in Robot-Assisted Surgery: Challenges and Benefits},'' \emph{IEEE Reviews in Biomedical Engineering}, vol.~9, pp. 49--65, 2016.

\bibitem{melnyk2020mechanical}
R.~Melnyk \emph{et~al.}, ``{Mechanical and functional validation of a perfused, robot-assisted partial nephrectomy simulation platform using a combination of 3D printing and hydrogel casting},'' \emph{World Journal of Urology}, vol.~38, no.~7, pp. 1631--1641, 2020.

\bibitem{gamberini2024vascular}
G.~Gamberini \emph{et~al.}, ``{Design and preliminary validation of a high-fidelity vascular simulator for robot-assisted manipulation},'' \emph{Scientific Reports}, 2024.

\bibitem{reiley2011objective}
C.~E. Reiley, H.~C. Lin, D.~D. Yuh, and G.~D. Hager, ``{Review of methods for objective surgical skill evaluation},'' \emph{Surgical Endoscopy}, 2011.

\bibitem{rahimi2024training}
A.~M. Rahimi, E.~Uluc, S.~F. Hardon, H.~J. Bonjer, D.~L. van~der Peet, and F.~Daams, ``{Training in Robotic-Assisted Surgery: A Systematic Review of Training Modalities and Objective and Subjective Assessment Methods},'' \emph{Surgical Endoscopy}, 2024.

\bibitem{costello2022review}
D.~M. Costello \emph{et~al.}, ``{A Review of Simulation Training and New 3D Computer-Generated Synthetic Organs for Robotic Surgery Education},'' \emph{Journal of Robotic Surgery}, vol.~16, no.~4, pp. 749--763, 2022.

\bibitem{seeger2025modalities}
P.~Seeger, N.~Kaldis, F.~Nickel, T.~Hackert, P.~M. Lykoudis, and A.~D. Giannou, ``{Surgical training simulation modalities in minimally invasive surgery: How to achieve evidence-based curricula by translational research},'' \emph{The American Journal of Surgery}, vol. 242, p. 116197, 2025.

\bibitem{howard2025simulation}
K.~K. Howard, H.~Makki, M.~Mi, N.~M. Novotny, and N.~Nguyen, ``{The value of simulation for training general surgery novices in robotic surgery: a systematic review},'' \emph{Journal of Robotic Surgery}, 2025.

\bibitem{bickford2025xr}
M.~Bickford, F.~Alruwaili, S.~Ragab, H.~Rothenberg, and M.~Abedin-Nasab, ``{Impact of Extended Reality on Robot-Assisted Surgery Training: A Systematic Review and Meta-Analysis},'' \emph{Journal of Robotic Surgery}, vol.~19, p. 412, 2025.

\bibitem{singh2026vr}
L.~Singh, A.~P. Rodrigues, and J.~Jenkins, ``{Does Training on Robotic Virtual Reality Simulators Improve the Post-Training Robotic Surgical Skills of Surgeons? A Systematic Review and Meta-Analysis},'' \emph{Journal of Minimal Access Surgery}, vol.~22, pp. 103--114, 2026.

\bibitem{kitagawa2005sensory}
M.~Kitagawa, D.~Dokko, A.~M. Okamura, and D.~D. Yuh, ``{Effect of sensory substitution on suture-manipulation forces for robotic surgical systems},'' \emph{The Journal of Thoracic and Cardiovascular Surgery}, vol. 129, no.~1, pp. 151--158, 2005.

\bibitem{abiri2019multimodal}
A.~Abiri \emph{et~al.}, ``{Multi-Modal Haptic Feedback for Grip Force Reduction in Robotic Surgery},'' \emph{Scientific Reports}, vol.~9, p. 5016, 2019.

\bibitem{masui2024vision}
K.~Masui \emph{et~al.}, ``{Vision-based estimation of manipulation forces by deep learning of laparoscopic surgical images obtained in a porcine excised kidney experiment},'' \emph{Scientific Reports}, vol.~14, p. 9686, 2024.

\bibitem{emerson2026effects}
A.~E. Emerson \emph{et~al.}, ``Effects of force feedback on trainee performance: A pilot study of the dv5 surgical robot,'' \emph{Journal of Surgical Education}, vol.~83, no.~9, p. 104038, 2026.

\bibitem{sweet2010unified}
R.~M. Sweet, D.~Hananel, and F.~Lawrenz, ``A unified approach to validation, reliability, and education study design for surgical technical skills training,'' \emph{Archives of Surgery}, vol. 145, no.~2, pp. 197--201, 2010.

\bibitem{alemozaffar2014tissue}
M.~Alemozaffar \emph{et~al.}, ``{Validation of a novel, tissue-based simulator for robot-assisted radical prostatectomy},'' \emph{Journal of Endourology}, vol.~28, pp. 995--1000, 2014.

\bibitem{kelly2012davinci}
D.~C. Kelly \emph{et~al.}, ``{Face, Content, and Construct Validation of the da Vinci Skills Simulator},'' \emph{Urology}, vol.~79, no.~5, pp. 1068--1072, 2012.

\bibitem{whittaker2016robotix}
G.~Whittaker \emph{et~al.}, ``{Validation of the RobotiX Mentor Robotic Surgery Simulator},'' \emph{Journal of Endourology}, vol.~30, no.~3, pp. 338--346, 2016.

\bibitem{yu2024orbit}
Q.~Yu \emph{et~al.}, ``{{Orbit-Surgical}: An Open-Simulation Framework for Learning Surgical Augmented Dexterity},'' in \emph{2024 IEEE International Conference on Robotics and Automation (ICRA)}, 2024, pp. 15\,509--15\,516.

\bibitem{ghazi2021croms}
A.~Ghazi \emph{et~al.}, ``{Multi-institutional validation of a perfused robot-assisted partial nephrectomy procedural simulation platform utilizing clinically relevant objective metrics of simulators (CROMS)},'' \emph{BJU International}, vol. 127, no.~6, pp. 645--653, 2021.

\bibitem{witthaus2020incorporation}
M.~W. Witthaus \emph{et~al.}, ``{Incorporation and validation of clinically relevant performance metrics of simulation (CRPMS) into a novel full-immersion simulation platform for nerve-sparing robot-assisted radical prostatectomy (NS-RARP) utilizing three-dimensional printing and hydrogel casting technology},'' \emph{BJU International}, vol. 125, no.~2, pp. 322--332, 2020.

\bibitem{wagner2002blunt}
C.~R. Wagner, N.~Stylopoulos, and R.~D. Howe, ``{The Role of Force Feedback in Surgery: Analysis of Blunt Dissection},'' in \emph{Proceedings of the 10th Symposium on Haptic Interfaces for Virtual Environment and Teleoperator Systems}, 2002, pp. 73--79.

\bibitem{goh2012gears}
A.~C. Goh, D.~W. Goldfarb, J.~C. Sander, B.~J. Miles, and B.~J. Dunkin, ``{Global Evaluative Assessment of Robotic Skills: Validation of a Clinical Assessment Tool to Measure Robotic Surgical Skills},'' \emph{The Journal of Urology}, 2012.

\bibitem{gao2014jigsaws}
Y.~Gao \emph{et~al.}, ``{JHU-ISI Gesture and Skill Assessment Working Set (JIGSAWS): A Surgical Activity Dataset for Human Motion Modeling},'' in \emph{Modeling and Monitoring of Computer Assisted Interventions (M2CAI), MICCAI Workshop}, 2014.

\bibitem{brown2023automated}
J.~D. Brown and K.~J. Kuchenbecker, ``{Effects of Automated Skill Assessment on Robotic Surgery Training},'' \emph{The International Journal of Medical Robotics and Computer Assisted Surgery}, vol.~19, no.~2, p. e2492, 2023.

\bibitem{gamberini2026multisite}
G.~Gamberini \emph{et~al.}, ``{Sensorized Vascular High-Fidelity Physical Simulator for Robot-Assisted Surgery Training: A Multisite Pilot Evaluation},'' \emph{Journal of Clinical Medicine}, vol.~15, no.~3, p. 1054, 2026.

\bibitem{takayasu2024traction}
K.~Takayasu, K.~Yoshida, T.~Matsuzaki, T.~Mishima, and H.~Kinoshita, ``{Development and evaluation of vesicourethral anastomosis bench-top model for measurement of traction force on urethra in robotic surgery},'' \emph{Surgical Endoscopy}, 2024.

\bibitem{lazar2023lobectomy}
J.~F. Lazar \emph{et~al.}, ``{Objective performance indicators of cardiothoracic residents are associated with vascular injury during robotic-assisted lobectomy on porcine models},'' \emph{Journal of Robotic Surgery}, vol.~17, no.~2, pp. 669--676, 2023.

\bibitem{melich2018rectal}
G.~Melich \emph{et~al.}, ``{Rectal Dissection Simulator for da Vinci Surgery: Details of Simulator Manufacturing With Evidence of Construct, Face, and Content Validity},'' \emph{Diseases of the Colon \& Rectum}, vol.~61, no.~4, pp. 514--519, 2018.

\bibitem{ghazi2021hydrogel}
A.~Ghazi, P.~Saba, R.~Melnyk, and J.~Joseph, ``{Utilizing 3D Printing and Hydrogel Casting for the Development of Patient-Specific Rehearsal Platforms for Robotic Assisted Partial Nephrectomies},'' \emph{Urology}, 2021.

\bibitem{mendelsohn2020transoral}
A.~H. Mendelsohn \emph{et~al.}, ``{Transoral Robotic Surgical Proficiency Via Real-Time Tactile Collision Awareness System},'' \emph{The Laryngoscope}, vol. 130, no.~S6, 2020.

\bibitem{deiturrate2024dafoes}
M.~De~Iturrate~Reyzabal, M.~Chen, W.~Huang, S.~Ourselin, and H.~Liu, ``{DaFoEs: Mixing Datasets Towards the Generalization of Vision-State Deep-Learning Force Estimation in Minimally Invasive Robotic Surgery},'' \emph{IEEE Robotics and Automation Letters}, vol.~9, no.~3, pp. 2527--2534, 2024.

\bibitem{kim2025srt}
\BIBentryALTinterwordspacing
J.~W. Kim \emph{et~al.}, ``{Surgical Robot Transformer (SRT): Imitation Learning for Surgical Tasks},'' in \emph{Proceedings of the 8th Conference on Robot Learning}, vol. 270, 2025, pp. 130--144. [Online]. Available: \url{https://proceedings.mlr.press/v270/kim25a.html}
\BIBentrySTDinterwordspacing

\bibitem{iso13485}
\BIBentryALTinterwordspacing
{International Organization for Standardization}, ``{ISO 13485:2016}: Medical devices -- quality management systems -- requirements for regulatory purposes,'' 2016. [Online]. Available: \url{https://www.iso.org/standard/59752.html}
\BIBentrySTDinterwordspacing

\bibitem{iso17025}
\BIBentryALTinterwordspacing
------, ``{ISO/IEC 17025:2017}: General requirements for the competence of testing and calibration laboratories,'' 2017. [Online]. Available: \url{https://www.iso.org/standard/66912.html}
\BIBentrySTDinterwordspacing

\bibitem{cheng2016reporting}
A.~Cheng \emph{et~al.}, ``{Reporting guidelines for health care simulation research: extensions to the CONSORT and STROBE statements},'' \emph{Advances in Simulation}, vol.~1, p.~25, 2016.

\bibitem{goh2015multi}
A.~C. Goh \emph{et~al.}, ``{Multi-Institutional Validation of Fundamental Inanimate Robotic Skills Tasks},'' \emph{Journal of Urology}, vol. 194, no.~6, pp. 1751--1756, 2015.

\bibitem{stegemann2013fundamental}
A.~P. Stegemann \emph{et~al.}, ``{Fundamental Skills of Robotic Surgery: A Multi-institutional Randomized Controlled Trial for Validation of a Simulation-based Curriculum},'' \emph{Urology}, vol.~81, no.~4, pp. 767--774, 2013.

\bibitem{satava2020proving}
R.~M. Satava \emph{et~al.}, ``{Proving the Effectiveness of the Fundamentals of Robotic Surgery (FRS) Skills Curriculum},'' \emph{Annals of Surgery}, vol. 272, no.~2, pp. 384--392, 2020.

\bibitem{king2009tactile}
C.-H. King \emph{et~al.}, ``{Tactile Feedback Induces Reduced Grasping Force in Robot-Assisted Surgery},'' \emph{IEEE Transactions on Haptics}, vol.~2, no.~2, pp. 103--110, 2009.

\bibitem{cook2016validation}
D.~A. Cook and R.~Hatala, ``Validation of educational assessments: a primer for simulation and beyond,'' \emph{Advances in Simulation}, vol.~1, p.~31, 2016.

\bibitem{goncalves2024raws}
M.~R. Gon\c{c}alves \emph{et~al.}, ``{RAWS4all project: validation of a new silicone model for robotic TAPP inguinal hernia repair},'' \emph{Surgical Endoscopy}, vol.~38, no.~3, pp. 1329--1341, 2024.

\bibitem{stransky2026robotic}
K.~Stransky, H.~Meyer, C.~Tallant, P.~Liacouras, W.~Sweeney, and B.~Franklin, ``{Robotic Instructional Platform for Surgery on the Abdominal Wall: A Validation Study for a Novel Simulation Model},'' \emph{Simulation in Healthcare: The Journal of the Society for Simulation in Healthcare}, vol.~21, no.~1, pp. 18--23, 2026.

\bibitem{wei2019threedimensional}
F.~Wei \emph{et~al.}, ``{Three-dimensional printed dry lab training models to simulate robotic-assisted pancreaticojejunostomy},'' \emph{ANZ Journal of Surgery}, vol.~89, no.~12, pp. 1631--1635, 2019.

\bibitem{gu2024optimized}
J.~Gu, J.~Cao, W.~Cao, Y.~Chen, and F.~Wei, ``{Optimized reusable modular 3D-printed models of choledochal cyst to simulate laparoscopic and robotic bilioenteric anastomosis},'' \emph{Scientific Reports}, vol.~14, no.~1, p. 8807, 2024.

\bibitem{wong2025novel}
L.-Y. Wong \emph{et~al.}, ``{Novel Robotic Esophagogastric Anastomosis Simulation Model for Skill Development and Training},'' \emph{Annals of Thoracic Surgery Short Reports}, vol.~3, no.~1, pp. 206--211, 2025.

\bibitem{towner2019creation}
M.~N. Towner \emph{et~al.}, ``{Creation and Piloting of a Model for Simulating a Minimally Invasive Myomectomy},'' \emph{Cureus}, 2019.

\bibitem{kunpalin2025fetoscopic}
Y.~Kunpalin \emph{et~al.}, ``{Fetoscopic Robotic Open Spina Bifida Treatment (FROST): A Preclinical Feasibility and Learning Curve Study},'' \emph{BJOG: An International Journal of Obstetrics \& Gynaecology}, vol. 132, no.~9, pp. 1259--1268, 2025.

\bibitem{vonrundstedt2017silicone}
F.-C. von Rundstedt, J.~M. Scovell, S.~Agrawal, J.~Zaneveld, and R.~E. Link, ``{Utility of patient-specific silicone renal models for planning and rehearsal of complex tumour resections prior to robot-assisted laparoscopic partial nephrectomy},'' \emph{BJU International}, vol. 119, no.~4, pp. 598--604, 2017.

\bibitem{wake2023printed}
N.~Wake \emph{et~al.}, ``{Impact of 3D printed models on quantitative surgical outcomes for patients undergoing robotic-assisted radical prostatectomy: a cohort study},'' \emph{Abdominal Radiology}, pp. 1401--1408, 2023.

\bibitem{hertz2024developing}
P.~Hertz \emph{et~al.}, ``{Developing a phantom for simulating robotic-assisted complete mesocolic excision using 3D printing and medical imaging},'' \emph{BMC Surgery}, vol.~24, no.~1, p.~72, 2024.

\bibitem{melnyk2022design}
R.~Melnyk \emph{et~al.}, ``{Design and Implementation of an Emergency Undocking Curriculum for Robotic Surgery},'' \emph{Simulation in Healthcare: The Journal of the Society for Simulation in Healthcare}, vol.~17, no.~2, pp. 78--87, 2022.

\bibitem{kheshvadjian2024hemorrhage}
M.~Kheshvadjian \emph{et~al.}, ``{Implementation and Validation of a High-Fidelity Simulation Model for Surgical Resident Training: Management of Acute Intraoperative Hemorrhage during Robot-Assisted Surgery},'' \emph{Urology}, vol. 191, pp. 185--192, 2024.

\bibitem{aizuddin2006sensor}
M.~Aizuddin, N.~Oshima, R.~Midorikawa, and A.~Takanishi, ``{Development of Sensor System for Effective Evaluation of Surgical Skill},'' in \emph{Proceedings of the First IEEE/RAS-EMBS International Conference on Biomedical Robotics and Biomechatronics (BioRob)}, 2006, pp. 678--683.

\bibitem{solis2008sensor}
J.~Solis, N.~Oshima, H.~Ishii, N.~Matsuoka, K.~Hatake, and A.~Takanishi, ``{Development of a Sensor System Towards the Acquisition of Quantitative Information of the Training Progress of Surgical Skills},'' in \emph{2008 2nd IEEE RAS/EMBS International Conference on Biomedical Robotics and Biomechatronics}, 2008, pp. 959--964.

\bibitem{donias2003porcine}
H.~W. Donias \emph{et~al.}, ``{A porcine beating heart model for robotic coronary artery surgery},'' \emph{The heart surgery forum}, vol.~6, no.~4, pp. 249--253, 2003.

\bibitem{trimlett2004totally}
R.~H.~J. Trimlett, A.~C.~D. Souza, A.~S. Coonar, K.~M. Jurgens, R.~Kuenzler, and J.~R. Pepper, ``{Toward totally endoscopic coronary artery surgery},'' \emph{Surgical Endoscopy}, vol.~18, no.~2, pp. 319--322, 2004.

\bibitem{halvorsen2006virtual}
F.~H. Halvorsen \emph{et~al.}, ``{Virtual reality simulator training equals mechanical robotic training in improving robot-assisted basic suturing skills},'' \emph{Surgical Endoscopy}, vol.~20, no.~10, pp. 1565--1569, 2006.

\bibitem{jacobs2007impact}
S.~Jacobs, D.~Holzhey, G.~Strauss, O.~Burgert, and V.~Falk, ``{The Impact of Haptic Learning in Telemanipulator-assisted Surgery},'' \emph{Surgical Laparoscopy, Endoscopy \& Percutaneous Techniques}, vol.~17, no.~5, pp. 402--406, 2007.

\bibitem{lerner2010training}
M.~A. Lerner, M.~Ayalew, W.~J. Peine, and C.~P. Sundaram, ``{Does Training on a Virtual Reality Robotic Simulator Improve Performance on the da Vinci Surgical System?}'' \emph{Journal of Endourology}, vol.~24, no.~3, pp. 467--472, 2010.

\bibitem{feifer2011randomized}
A.~Feifer, A.~Al-Ammari, E.~Kovac, J.~Delisle, S.~Carrier, and M.~Anidjar, ``{Randomized controlled trial of virtual reality and hybrid simulation for robotic surgical training},'' \emph{BJU International}, vol. 108, no.~10, pp. 1652--1656, 2011.

\bibitem{arain2012comprehensive}
N.~A. Arain \emph{et~al.}, ``{Comprehensive proficiency-based inanimate training for robotic surgery: reliability, feasibility, and educational benefit},'' \emph{Surgical Endoscopy}, vol.~26, no.~10, pp. 2740--2745, 2012.

\bibitem{hung2012validation}
A.~J. Hung \emph{et~al.}, ``{Validation of a novel robotic-assisted partial nephrectomy surgical training model},'' \emph{BJU International}, vol. 110, no.~6, pp. 870--874, 2012.

\bibitem{jenison2012robotic}
E.~L. Jenison, K.~M. Gil, T.~S. Lendvay, and M.~S. Guy, ``{Robotic Surgical Skills: Acquisition, Maintenance, and Degradation},'' \emph{JSLS : Journal of the Society of Laparoendoscopic Surgeons}, vol.~16, no.~2, pp. 218--228, 2012.

\bibitem{kilic2012effect}
G.~S. Kilic, T.~M. Walsh, M.~Borahay, B.~Zeybek, M.~Wen, and D.~Breitkopf, ``{Effect of Residents' Previous Laparoscopic Surgery Experience on Initial Robotic Suturing Experience},'' \emph{ISRN Obstetrics and Gynecology}, vol. 2012, pp. 1--4, 2012.

\bibitem{cho2013virtual}
J.~S. Cho \emph{et~al.}, ``{Virtual Reality Training Improves da Vinci Performance: A Prospective Trial},'' \emph{Journal of Laparoendoscopic \& Advanced Surgical Techniques}, vol.~23, no.~12, pp. 992--998, 2013.

\bibitem{hung2013comparative}
A.~J. Hung, I.~S. Jayaratna, K.~Teruya, M.~M. Desai, I.~S. Gill, and A.~C. Goh, ``{Comparative assessment of three standardized robotic surgery training methods},'' \emph{BJU International}, vol. 112, no.~6, pp. 864--871, 2013.

\bibitem{bric2014proficiency}
J.~Bric, M.~Connolly, A.~Kastenmeier, M.~Goldblatt, and J.~C. Gould, ``{Proficiency training on a virtual reality robotic surgical skills curriculum},'' \emph{Surgical Endoscopy}, vol.~28, no.~12, pp. 3343--3348, 2014.

\bibitem{guseila2014virtual}
L.~M. Guseila, A.~Saranathan, E.~L. Jenison, K.~M. Gil, and J.~J. Elias, ``{Using virtual reality to maintain surgical skills during periods of robotic surgery inactivity},'' \emph{Journal of Robotic Surgery}, vol.~8, no.~3, pp. 261--268, 2014.

\bibitem{guseila2014training}
------, ``{Training to maintain surgical skills during periods of robotic surgery inactivity},'' \emph{The International Journal of Medical Robotics and Computer Assisted Surgery}, vol.~10, no.~2, pp. 237--243, 2014.

\bibitem{kim2015concurrent}
J.~Y. Kim \emph{et~al.}, ``{Concurrent and predictive validation of robotic simulator Tube 3 module},'' \emph{Korean Journal of Urology}, vol.~56, no.~11, p. 756, 2015.

\bibitem{raza2015surgical}
S.~J. Raza \emph{et~al.}, ``{Surgical Competency for Urethrovesical Anastomosis During Robot-assisted Radical Prostatectomy: Development and Validation of the Robotic Anastomosis Competency Evaluation},'' \emph{Urology}, vol.~85, no.~1, pp. 27--32, 2015.

\bibitem{whitehurst2015comparison}
S.~V. Whitehurst \emph{et~al.}, ``{Comparison of Two Simulation Systems to Support Robotic-Assisted Surgical Training: A Pilot Study (Swine Model)},'' \emph{Journal of Minimally Invasive Gynecology}, vol.~22, no.~3, pp. 483--488, 2015.

\bibitem{aghazadeh2016performance}
M.~A. Aghazadeh, M.~A. Mercado, M.~M. Pan, B.~J. Miles, and A.~C. Goh, ``{Performance of robotic simulated skills tasks is positively associated with clinical robotic surgical performance},'' \emph{BJU International}, vol. 118, no.~3, pp. 475--481, 2016.

\bibitem{siddiqui2016establishing}
N.~Y. Siddiqui \emph{et~al.}, ``{Establishing Benchmarks For Minimum Competence With Dry Lab Robotic Surgery Drills},'' \emph{Journal of Minimally Invasive Gynecology}, vol.~23, no.~4, pp. 633--638, 2016.

\bibitem{sobel2016implementation}
R.~H. Sobel, R.~Blanco, P.~K. Ha, J.~A. Califano, R.~Kumar, and J.~D. Richmon, ``{Implementation of a comprehensive competency-based transoral robotic surgery training curriculum with ex vivo dissection models},'' \emph{Head \& Neck}, vol.~38, no.~10, pp. 1553--1563, 2016.

\bibitem{valdis2016cardiac}
M.~Valdis, M.~W.~A. Chu, C.~Schlachta, and B.~Kiaii, ``{Evaluation of robotic cardiac surgery simulation training: A randomized controlled trial},'' \emph{The Journal of Thoracic and Cardiovascular Surgery}, vol. 151, no.~6, pp. 1498--1505.e2, 2016.

\bibitem{podolsky2017infant}
D.~J. Podolsky, D.~M. Fisher, K.~W. Y.~W. Riff, T.~Looi, J.~M. Drake, and C.~R. Forrest, ``{Infant Robotic Cleft Palate Surgery: A Feasibility Assessment Using a Realistic Cleft Palate Simulator},'' \emph{Plastic \& Reconstructive Surgery}, vol. 139, no.~2, pp. 455e--465e, 2017.

\bibitem{tam2017biotissue}
V.~Tam \emph{et~al.}, ``{Robotic Pancreatoduodenectomy Biotissue Curriculum has Validity and Improves Technical Performance for Surgical Oncology Fellows},'' \emph{Journal of Surgical Education}, vol.~74, no.~6, pp. 1057--1065, 2017.

\bibitem{vargas2017transferability}
M.~V. Vargas \emph{et~al.}, ``{Transferability of Virtual Reality, Simulation-Based, Robotic Suturing Skills to a Live Porcine Model in Novice Surgeons: A Single-Blind Randomized Controlled Trial},'' \emph{Journal of Minimally Invasive Gynecology}, vol.~24, no.~3, pp. 420--425, 2017.

\bibitem{davila2018robotic}
D.~G. Davila, M.~C. Helm, M.~J. Frelich, J.~C. Gould, and M.~I. Goldblatt, ``{Robotic skills can be aided by laparoscopic training},'' \emph{Surgical Endoscopy}, vol.~32, no.~6, pp. 2683--2688, 2018.

\bibitem{maddox2018printed}
M.~M. Maddox, A.~Feibus, J.~Liu, J.~Wang, R.~Thomas, and J.~L. Silberstein, ``{3D-printed soft-tissue physical models of renal malignancies for individualized surgical simulation: a feasibility study},'' \emph{Journal of Robotic Surgery}, vol.~12, no.~1, pp. 27--33, 2018.

\bibitem{monda2018development}
S.~M. Monda \emph{et~al.}, ``{Development and Validity of a Silicone Renal Tumor Model for Robotic Partial Nephrectomy Training},'' \emph{Urology}, vol. 114, pp. 114--120, 2018.

\bibitem{vonrundstedt2018validation}
F.-C. von Rundstedt \emph{et~al.}, ``{Validation of a Simulation-training Model for Robotic Intracorporeal Bowel Anastomosis Using a Step-by-step Technique},'' \emph{Urology}, vol. 120, pp. 125--130, 2018.

\bibitem{yu2018development}
H.~W. Yu \emph{et~al.}, ``{Development of a surgical training model for bilateral axillo-breast approach robotic thyroidectomy},'' \emph{Surgical Endoscopy}, vol.~32, no.~3, pp. 1360--1367, 2018.

\bibitem{johnson2019uva}
B.~A. Johnson, M.~Timberlake, R.~L. Steinberg, M.~Kosemund, B.~Mueller, and J.~C. Gahan, ``{Design and Validation of a Low-Cost, High-Fidelity Model for Urethrovesical Anastomosis in Radical Prostatectomy},'' \emph{Journal of Endourology}, vol.~33, no.~4, pp. 331--336, 2019.

\bibitem{bendre2020robotic}
H.~H. Bendre, A.~Rajender, P.~V. Barbosa, and S.~E.~L. Wason, ``{Robotic dismembered pyeloplasty surgical simulation using a 3D-printed silicone-based model: development, face validation and crowdsourced learning outcomes assessment},'' \emph{Journal of Robotic Surgery}, vol.~14, no.~6, pp. 897--902, 2020.

\bibitem{raison2020virtually}
N.~Raison, A.~Gavazzi, T.~Abe, K.~Ahmed, and P.~Dasgupta, ``{Virtually Competent: A Comparative Analysis of Virtual Reality and Dry-Lab Robotic Simulation Training},'' \emph{Journal of Endourology}, vol.~34, no.~3, pp. 379--384, 2020.

\bibitem{shee2020vivo}
K.~Shee, K.~Koo, X.~Wu, F.~M. Ghali, R.~J. Halter, and E.~S. Hyams, ``{A novel ex vivo trainer for robotic vesicourethral anastomosis},'' \emph{Journal of Robotic Surgery}, vol.~14, no.~1, pp. 21--27, 2020.

\bibitem{chow2021vivo}
A.~K. Chow \emph{et~al.}, ``{Ex Vivo Porcine Model for Robot-Assisted Partial Nephrectomy Simulation at a High-Volume Tertiary Center: Resident Perception and Validation Assessment Using the Global Evaluative Assessment of Robotic Skills Tool},'' \emph{Journal of Endourology}, vol.~35, no.~6, pp. 878--884, 2021.

\bibitem{olsen2021test}
R.~G. Olsen, F.~Bjerrum, L.~Konge, J.~V. Jepsen, N.~H. Azawi, and S.~H. Bube, ``{Validation of a Novel Simulation-Based Test in Robot-Assisted Radical Prostatectomy},'' \emph{Journal of Endourology}, vol.~35, no.~8, pp. 1265--1272, 2021.

\bibitem{raison2021procedural}
N.~Raison, P.~Harrison, T.~Abe, A.~Aydin, K.~Ahmed, and P.~Dasgupta, ``{Procedural virtual reality simulation training for robotic surgery: a randomised controlled trial},'' \emph{Surgical Endoscopy}, vol.~35, no.~12, pp. 6897--6902, 2021.

\bibitem{schmidt2022development}
M.~W. Schmidt \emph{et~al.}, ``{Development and validity evidence of an objective structured assessment of technical skills score for minimally invasive linear-stapled, hand-sewn intestinal anastomoses: the A-OSATS score},'' \emph{Surgical Endoscopy}, vol.~36, no.~6, pp. 4529--4541, 2022.

\bibitem{atroshchenko2023cardiac}
G.~V. Atroshchenko \emph{et~al.}, ``{Simulation-based assessment of robotic cardiac surgery skills: An international multicenter, cross-specialty trial},'' \emph{JTCVS Open}, vol.~16, pp. 619--627, 2023.

\bibitem{campi2023first}
R.~Campi \emph{et~al.}, ``{The First Entirely 3D-Printed Training Model for Robot-assisted Kidney Transplantation: The RAKT Box},'' \emph{European Urology Open Science}, vol.~53, pp. 98--105, 2023.

\bibitem{atroshchenko2024examining}
G.~V. Atroshchenko \emph{et~al.}, ``{Examining the learning curves in robotic cardiac surgery wet lab simulation training},'' \emph{Interdisciplinary CardioVascular and Thoracic Surgery}, vol.~40, no.~1, p. ivae227, 2024.

\bibitem{ayed2024learning}
A.~Ayed, P.~Kallidonis, V.~Tatanis, A.~Peteinaris, E.~Liatsikos, and G.~Natchagande, ``{The learning curve for robotic-assisted pyeloplasty in urologists with no prior robotic experience using an <i>ex-vivo</i> model: A prospective, controlled study},'' \emph{Archivio Italiano di Urologia e Andrologia}, 2024.

\bibitem{dossantosalmeidafarinha2024development}
R.~J. dos Santos Almeida~Farinha \emph{et~al.}, ``{Development and validation of metrics for a new RAPN training model},'' \emph{Journal of Robotic Surgery}, vol.~18, no.~1, p. 153, 2024.

\bibitem{haque2024competency}
T.~F. Haque \emph{et~al.}, ``{Competency in Robotic Surgery: Standard Setting for Robotic Suturing Using Objective Assessment and Expert Evaluation},'' \emph{Journal of Surgical Education}, vol.~81, no.~3, pp. 422--430, 2024.

\bibitem{hermans2024validation}
T.~Hermans, J.~M. Snoeks, F.~vom Dorp, C.~Wiesner, T.~Steiner, and F.-C. von Rundstedt, ``{Validation of a 3D-printed robot-assisted partial nephrectomy training model},'' \emph{BJUI Compass}, vol.~5, no.~1, pp. 90--100, 2024.

\bibitem{kunitsky2024creation}
K.~Kunitsky \emph{et~al.}, ``{Creation and validation of a novel low-cost dry lab for early resident training and assessment of robotic prostatectomy technical proficiency},'' \emph{Current Urology}, vol.~18, no.~2, pp. 133--138, 2024.

\bibitem{rail2024learning}
B.~Rail \emph{et~al.}, ``{Learning Curve of a Robotic Bio-Tissue Intestinal Anastomosis: Implications for Surgical Training Curricula},'' \emph{Journal of Surgical Education}, vol.~81, no.~12, p. 103296, 2024.

\bibitem{kraftician2025transfer}
J.~D. Kraftician \emph{et~al.}, ``{Biotissue Curriculum Translates to Performance in the Operating Room for Gastrojejunostomy and Hepaticojejunostomy in Robotic Pancreaticoduodenectomy},'' \emph{Journal of Surgical Education}, vol.~82, no.~2, p. 103395, 2025.

\bibitem{liakos2025european}
N.~Liakos \emph{et~al.}, ``{European basic laparoscopic urological skills: a feasibility study in a setting for robot-assisted surgery},'' \emph{Frontiers in Surgery}, vol.~12, p. 1566840, 2025.

\bibitem{moran2025inter}
G.~W. Moran \emph{et~al.}, ``{An Inter-Residency Robotic Surgery Simulation Tournament Using a Novel Gamified Dry Lab Curriculum for Urology Trainees},'' \emph{Urology}, vol. 206, pp. 255--263, 2025.

\bibitem{sarikaya2025feedback}
A.~F. Sarikaya \emph{et~al.}, ``{The contribution of personalized video feedback to robotic partial nephrectomy training in realistic 3D tumor kidney models: design, production and implementation},'' \emph{Frontiers in Surgery}, vol.~12, p. 1615817, 2025.

\bibitem{dadashian2026training}
E.~Dadashian \emph{et~al.}, ``{Training Feedback Tailored to Technical Skills Expedites Proficiency in Performing Watertight Vesicourethral Anastomoses: A Randomized Controlled Trial},'' \emph{Journal of Surgical Education}, vol.~83, no.~5, p. 103937, 2026.

\bibitem{hansen2026dyad}
E.~B. Hansen, A.~Schram, P.~S. Kingo, K.~Ljungmann, J.~B. Jensen, and R.~D. Jensen, ``{Simulation-based training in robot-assisted laparoscopic surgery (RALS): a randomized comparison of co-regulated and instructor-regulated dyad training},'' \emph{Global Surgical Education -- Journal of the Association for Surgical Education}, p.~59, 2026.

\bibitem{hays2026impact}
S.~B. Hays \emph{et~al.}, ``{Impact of a Robotic Inanimate Training Curriculum vs Virtual Reality Alone on Surgical Resident Technical Skill and Stress},'' \emph{Journal of the American College of Surgeons}, vol. 242, no.~2, pp. 280--287, 2026.

\bibitem{nunezrocha2026decay}
R.~E. Nunez-Rocha \emph{et~al.}, ``{Evaluating robotic surgery skills decay and maintenance of proficiency in a high-fidelity simulated environment},'' \emph{Surgical Endoscopy}, vol.~40, no.~8, pp. 6696--6705, 2026.

\bibitem{puliatti2026randomised}
S.~Puliatti \emph{et~al.}, ``{Randomised trial on the economic impact of proficiency-based progression vs conventional robotic surgical training},'' \emph{BJU International}, vol. 137, no.~3, pp. 493--501, 2026.

\bibitem{romano2026comparative}
G.~Romano \emph{et~al.}, ``{Comparative Effectiveness of Physical and Virtual Reality Simulators in Robotic Surgical Training},'' \emph{Journal of Clinical Medicine}, vol.~15, no.~6, p. 2298, 2026.

\bibitem{narazaki2007objective}
K.~Narazaki, D.~Oleynikov, and N.~Stergiou, ``{Objective Assessment of Proficiency with Bimanual Inanimate Tasks in Robotic Laparoscopy},'' \emph{Journal of Laparoendoscopic \& Advanced Surgical Techniques}, vol.~17, no.~1, pp. 47--52, 2007.

\bibitem{judkins2008enhanced}
T.~N. Judkins, D.~Oleynikov, and N.~Stergiou, ``Enhanced robotic surgical training using augmented visual feedback,'' \emph{Surgical Innovation}, 2008.

\bibitem{judkins2008objective}
------, ``{Objective evaluation of expert performance during human robotic surgical procedures},'' \emph{Journal of Robotic Surgery}, vol.~1, no.~4, pp. 307--312, 2008.

\bibitem{judkins2009electromyographic}
------, ``{Electromyographic response is altered during robotic surgical training with augmented feedback},'' \emph{Journal of Biomechanics}, vol.~42, no.~1, pp. 71--76, 2009.

\bibitem{jonsson2011promis}
M.~N. Jonsson \emph{et~al.}, ``{ProMIS Can Serve as a da Vinci Simulator---A Construct Validity Study},'' \emph{Journal of Endourology}, vol.~25, no.~2, pp. 345--350, 2011.

\bibitem{mcdonough2011initial}
P.~S. McDonough, T.~J. Tausch, A.~C. Peterson, and T.~C. Brand, ``{Initial validation of the ProMIS surgical simulator as an objective measure of robotic task performance},'' \emph{Journal of Robotic Surgery}, vol.~5, no.~3, pp. 195--199, 2011.

\bibitem{curry2012objective}
M.~Curry \emph{et~al.}, ``{Objective assessment in residency-based training for transoral robotic surgery},'' \emph{The Laryngoscope}, vol. 122, no.~10, pp. 2184--2192, 2012.

\bibitem{tausch2012content}
T.~J. Tausch, T.~M. Kowalewski, L.~W. White, P.~S. McDonough, T.~C. Brand, and T.~S. Lendvay, ``{Content and Construct Validation of a Robotic Surgery Curriculum Using an Electromagnetic Instrument Tracker},'' \emph{Journal of Urology}, vol. 188, no.~3, pp. 919--923, 2012.

\bibitem{vallabhajosula2013skills}
S.~Vallabhajosula, T.~N. Judkins, M.~Mukherjee, I.~H. Suh, D.~Oleynikov, and K.-C. Siu, ``{Skills Learning in Robot-Assisted Surgery Is Benefited by Task-Specific Augmented Feedback},'' \emph{Surgical Innovation}, vol.~20, no.~6, pp. 639--647, 2013.

\bibitem{jarc2015face}
A.~M. Jarc and M.~Curet, ``{Face, content, and construct validity of four, inanimate training exercises using the da Vinci Si surgical system configured with Single-Site instrumentation},'' \emph{Surgical Endoscopy}, vol.~29, no.~8, pp. 2298--2304, 2015.

\bibitem{chen2022robot}
Z.~Chen \emph{et~al.}, ``{Robot-assisted ex vivo neobladder reconstruction: preliminary results of surgical skill evaluation},'' \emph{International Journal of Computer Assisted Radiology and Surgery}, vol.~17, no.~12, pp. 2315--2323, 2022.

\bibitem{oh2023comparison}
D.~S. Oh \emph{et~al.}, ``{Comparison of Global Evaluative Assessment of Robotic Surgery with objective performance indicators for the assessment of skill during robotic-assisted thoracic surgery},'' \emph{Surgery}, vol. 174, no.~6, pp. 1349--1355, 2023.

\bibitem{oh2023differences}
D.~Oh \emph{et~al.}, ``{Differences Between Attending and Trainee Surgeon Performance Using Objective Performance Indicators During Robot-Assisted Lobectomy},'' \emph{Innovations: Technology and Techniques in Cardiothoracic and Vascular Surgery}, vol.~18, no.~5, pp. 479--488, 2023.

\bibitem{choksi2025standardizing}
S.~Choksi \emph{et~al.}, ``{Standardizing surgical training with objective performance indicators: a prospective cohort study},'' \emph{Surgical Endoscopy}, vol.~39, no.~4, pp. 2316--2323, 2025.

\bibitem{murillo2026integrating}
A.~D. Murillo \emph{et~al.}, ``{Integrating Video and Objective Performance Data: Development of VORTEX-SPV for Assessing Robotic Lobectomy Skills},'' \emph{Innovations: Technology and Techniques in Cardiothoracic and Vascular Surgery}, vol.~21, no.~1, pp. 64--72, 2026.

\bibitem{rowland2026design}
D.~Rowland and A.~M. Fey, ``{Design of Bi-Manual Vibrotactile Guidance Wristbands Validated Through a Surgical Robotic Training Task},'' in \emph{2026 IEEE Haptics Symposium (HAPTICS)}, 2026, pp. 1--13.

\bibitem{currie2013evaluating}
M.~E. Currie \emph{et~al.}, ``{Evaluating the Effect of Three-Dimensional Visualization on Force Application and Performance Time during Robotics-Assisted Mitral Valve Repair},'' \emph{Innovations: Technology and Techniques in Cardiothoracic and Vascular Surgery}, vol.~8, no.~3, pp. 199--205, 2013.

\bibitem{oh2018material}
J.-S. Oh, J.~W. Sohn, and S.-B. Choi, ``{Material Characterization of Hardening Soft Sponge Featuring MR Fluid and Application of 6-DOF MR Haptic Master for Robot-Assisted Surgery},'' \emph{Materials}, vol.~11, no.~8, p. 1268, 2018.

\bibitem{bahar2019surgeon}
L.~Bahar, Y.~Sharon, and I.~Nisky, ``{Surgeon-Centered Analysis of Robot-Assisted Needle Driving Under Different Force Feedback Conditions},'' \emph{Frontiers in Neurorobotics}, vol.~13, p. 108, 2020.

\bibitem{chua2020task}
Z.~Chua, A.~M. Jarc, S.~M. Wren, I.~Nisky, and A.~M. Okamura, ``{Task Dynamics of Prior Training Influence Visual Force Estimation Ability During Teleoperation},'' \emph{IEEE Transactions on Medical Robotics and Bionics}, vol.~2, no.~4, pp. 586--597, 2020.

\bibitem{machaca2022wrist}
S.~Machaca, E.~Cao, A.~Chi, G.~Adrales, K.~J. Kuchenbecker, and J.~D. Brown, ``{Wrist-Squeezing Force Feedback Improves Accuracy and Speed in Robotic Surgery Training},'' in \emph{2022 9th IEEE RAS/EMBS International Conference for Biomedical Robotics and Biomechatronics (BioRob)}, 2022, pp. 1--8.

\bibitem{vonbechtolsheim2024development}
F.~von Bechtolsheim \emph{et~al.}, ``{The development of tissue handling skills is sufficient and comparable after training in virtual reality or on a surgical robotic system: a prospective randomized trial},'' \emph{Surgical Endoscopy}, vol.~38, no.~5, pp. 2900--2910, 2024.

\bibitem{sharon2025augmenting}
Y.~Sharon, T.~Nevo, D.~Naftalovich, L.~Bahar, Y.~Refaely, and I.~Nisky, ``{Augmenting Robot-Assisted Pattern-Cutting With Periodic Perturbations: Can We Make Dry Lab Training More Realistic?}'' \emph{IEEE Transactions on Biomedical Engineering}, vol.~72, no.~1, pp. 264--275, 2025.

\bibitem{brown2017contact}
J.~D. Brown, C.~E. O'Brien, S.~C. Leung, K.~R. Dumon, D.~I. Lee, and K.~J. Kuchenbecker, ``{Using Contact Forces and Robot Arm Accelerations to Automatically Rate Surgeon Skill at Peg Transfer},'' \emph{IEEE Transactions on Biomedical Engineering}, vol.~64, no.~9, pp. 2263--2275, 2017.

\bibitem{schuler2023predicting}
N.~Schuler \emph{et~al.}, ``{Predicting Surgical Experience After Robotic Nerve-sparing Radical Prostatectomy Simulation Using a Machine Learning--based Multimodal Analysis of Objective Performance Metrics},'' \emph{Urology Practice}, vol.~10, no.~5, pp. 447--455, 2023.

\bibitem{mazzotta2026preliminary}
A.~D. Mazzotta \emph{et~al.}, ``{Preliminary translational assessment of robotic surgery skills for vascular dissection: from simulator to in vivo porcine model},'' \emph{Journal of Robotic Surgery}, vol.~20, no.~1, p. 730, 2026.

\bibitem{bur2017evaluation}
A.~M. Bur \emph{et~al.}, ``{Evaluation of high-fidelity simulation as a training tool in transoral robotic surgery},'' \emph{The Laryngoscope}, vol. 127, no.~12, pp. 2790--2795, 2017.

\bibitem{waters2022utilising}
I.~Waters, D.~Jones, A.~Alazmani, and P.~R. Culmer, ``{Utilising Incipient Slip for Grasping Automation in Robot Assisted Surgery},'' \emph{IEEE Robotics and Automation Letters}, vol.~7, no.~2, pp. 1071--1078, 2022.

\bibitem{zhu2022robot}
L.~Zhu, J.~Shen, S.~Yang, and A.~Song, ``{Robot-Assisted Retraction for Transoral Surgery},'' \emph{IEEE Robotics and Automation Letters}, vol.~7, no.~4, pp. 12\,102--12\,109, 2022.

\bibitem{gomez2025simulation}
E.~D. Gomez, H.~M. Husin, K.~R. Dumon, N.~N. Williams, and K.~J. Kuchenbecker, ``{Simulation training with haptic feedback of instrument vibrations reduces resident workload during live robot-assisted sleeve gastrectomy},'' \emph{Surgical Endoscopy}, vol.~39, no.~3, pp. 1523--1535, 2025.

\bibitem{nakashima2025vivo}
H.~Nakashima \emph{et~al.}, ``{In vivo evaluation of tissue damage from varying grasping forces using the Saroa surgical system},'' \emph{Scientific Reports}, vol.~15, no.~1, p. 10043, 2025.

\bibitem{moore2026motor}
A.~G. Moore, E.~L. Servais, J.~Wall, S.~Purohit, and M.~Garibaldi, ``{Motor learning with force feedback instruments among laparoscopic surgeons and residents},'' \emph{Journal of Robotic Surgery}, vol.~20, no.~1, p. 992, 2026.

\bibitem{gao2018learning}
C.~Gao, X.~Liu, M.~Peven, M.~Unberath, and A.~Reiter, ``{Learning to See Forces: Surgical Force Prediction with RGB-Point Cloud Temporal Convolutional Networks},'' \emph{Lecture Notes in Computer Science}, pp. 118--127, 2018.

\bibitem{haouchine2018vision}
N.~Haouchine, W.~Kuang, S.~Cotin, and M.~Yip, ``{Vision-Based Force Feedback Estimation for Robot-Assisted Surgery Using Instrument-Constrained Biomechanical Three-Dimensional Maps},'' \emph{IEEE Robotics and Automation Letters}, vol.~3, no.~3, pp. 2160--2165, 2018.

\bibitem{chua2021force}
Z.~Chua, A.~M. Jarc, and A.~M. Okamura, ``{Toward Force Estimation in Robot-Assisted Surgery using Deep Learning with Vision and Robot State},'' in \emph{2021 IEEE International Conference on Robotics and Automation (ICRA)}, 2021, pp. 12\,335--12\,341.

\bibitem{tran2020deep}
N.~Tran, J.~Y. Wu, A.~Deguet, and P.~Kazanzides, ``{A Deep Learning Approach to Intrinsic Force Sensing on the da Vinci Surgical Robot},'' in \emph{2020 Fourth IEEE International Conference on Robotic Computing (IRC)}, 2020, pp. 25--32.

\bibitem{tagliabue2021data}
E.~Tagliabue \emph{et~al.}, ``{Data-Driven Intra-Operative Estimation of Anatomical Attachments for Autonomous Tissue Dissection},'' \emph{IEEE Robotics and Automation Letters}, vol.~6, no.~2, pp. 1856--1863, 2021.

\bibitem{neidhardt2023optical}
M.~Neidhardt, R.~Mieling, M.~Bengs, and A.~Schlaefer, ``Optical force estimation for interactions between tool and soft tissues,'' \emph{Scientific Reports}, vol.~13, p. 506, 2023.

\bibitem{sabique2024stereovision}
P.~V. Sabique, G.~Pasupathy, S.~Kalaimagal, G.~Shanmugasundar, and V.~K. Muneer, ``{A Stereovision-based Approach for Retrieving Variable Force Feedback in Robotic-Assisted Surgery Using Modified Inception ResNet V2 Networks},'' \emph{Journal of Intelligent \& Robotic Systems}, vol. 110, no.~2, p.~81, 2024.

\bibitem{khan2025development}
A.~Khan, H.~Yang, D.~R.~S. Habib, D.~Ali, and J.~Y. Wu, ``{Development of a machine learning-based tension measurement method in robotic surgery},'' \emph{Surgical Endoscopy}, vol.~39, no.~5, pp. 3422--3428, 2025.

\bibitem{le2026shared}
X.~Le, N.~Jiang, P.~Shao, B.~Burkhart, P.~Kazanzides, and U.~Tumerdem, ``{Shared Haptic Control for Surgical Skill Transfer on a Dual-Console da Vinci Research Kit},'' in \emph{2026 IEEE International Conference on Robotics and Automation (ICRA)}, 2026, pp. 9799--9806.

\bibitem{setti2019multirobots}
F.~Setti \emph{et~al.}, ``{A Multirobots Teleoperated Platform for Artificial Intelligence Training Data Collection in Minimally Invasive Surgery},'' in \emph{2019 International Symposium on Medical Robotics (ISMR)}, 2019, pp. 1--7.

\bibitem{oh2024comprehensive}
K.-H. Oh \emph{et~al.}, ``{Comprehensive Robotic Cholecystectomy Dataset (CRCD): Integrating Kinematics, Pedal Signals, and Endoscopic Videos},'' in \emph{2024 International Symposium on Medical Robotics (ISMR)}, 2024, pp. 1--7.

\bibitem{atroshchenko2025artificial}
G.~V. Atroshchenko, L.~R. Korup, N.~Hashemi, L.~R. {\O}stergaard, M.~G. Tolsgaard, and S.~Rasmussen, ``{Artificial intelligence-based action recognition and skill assessment in robotic cardiac surgery simulation: a feasibility study},'' \emph{Journal of Robotic Surgery}, vol.~19, no.~1, p. 384, 2025.

\bibitem{hashemi2025video}
N.~Hashemi \emph{et~al.}, ``{Video-based robotic surgical action recognition and skills assessment on porcine models using deep learning},'' \emph{Surgical Endoscopy}, vol.~39, no.~3, pp. 1709--1719, 2025.

\bibitem{hansen2026imitatecholec}
P.~Hansen \emph{et~al.}, ``{ImitateCholec: A Multimodal Dataset for Long-Horizon Imitation Learning in Robotic Cholecystectomy},'' \emph{Scientific Data}, vol.~13, no.~1, p. 210, 2026.

\bibitem{spagnulo2026precision}
R.~Spagnulo \emph{et~al.}, ``{From precision to strength: computer vision for suture quality assessment---an ex vivo pilot study},'' \emph{Surgical Endoscopy}, vol.~40, no.~3, pp. 1913--1924, 2026.

\bibitem{zhou2026surgsync}
H.~Zhou \emph{et~al.}, ``{SurgSync: Time-Synchronized Multi-Modal Data Collection Framework and Dataset for Surgical Robotics},'' in \emph{2026 IEEE International Conference on Robotics and Automation (ICRA)}, 2026, pp. 10\,315--10\,322.

\bibitem{shademan2016supervised}
A.~Shademan, R.~S. Decker, J.~D. Opfermann, S.~Leonard, A.~Krieger, and P.~C.~W. Kim, ``{Supervised autonomous robotic soft tissue surgery},'' \emph{Science Translational Medicine}, vol.~8, no. 337, 2016.

\bibitem{saeidi2022autonomous}
H.~Saeidi \emph{et~al.}, ``{Autonomous robotic laparoscopic surgery for intestinal anastomosis},'' \emph{Science Robotics}, vol.~7, no.~62, p. eabj2908, 2022.

\bibitem{ge2024enhancing}
J.~Ge, E.~Kilmer, L.~J. Mady, J.~D. Opfermann, and A.~Krieger, ``{Enhancing Surgical Precision in Autonomous Robotic Incisions via Physics-Based Tissue Cutting Simulation},'' in \emph{2024 IEEE/RSJ International Conference on Intelligent Robots and Systems (IROS)}, 2024, pp. 2421--2428.

\bibitem{hu2024occlusion}
J.~Hu, D.~Jones, M.~R. Dogar, and P.~Valdastri, ``{Occlusion-Robust Autonomous Robotic Manipulation of Human Soft Tissues With 3-D Surface Feedback},'' \emph{IEEE Transactions on Robotics}, vol.~40, pp. 624--638, 2024.

\bibitem{marahrens2024ultrasound}
N.~Marahrens, D.~Jones, N.~Murasovs, C.~S. Biyani, and P.~Valdastri, ``{An Ultrasound-Guided System for Autonomous Marking of Tumor Boundaries During Robot-Assisted Surgery},'' \emph{IEEE Transactions on Medical Robotics and Bionics}, vol.~6, no.~4, pp. 1699--1712, 2024.

\bibitem{ou2024autonomous}
Y.~Ou, A.~Soleymani, X.~Li, and M.~Tavakoli, ``{Autonomous Blood Suction for Robot-Assisted Surgery: A Sim-to-Real Reinforcement Learning Approach},'' \emph{IEEE Robotics and Automation Letters}, vol.~9, no.~8, pp. 7246--7253, 2024.

\bibitem{lee2025vaisi}
J.~Lee, T.~Marotta, S.~McLachlin, A.~Wong, and Y.~Hu, ``{VAISI: Vision-Based Adaptive Impedance-Control for Surgical Incisions},'' in \emph{2025 IEEE-RAS 24th International Conference on Humanoid Robots (Humanoids)}, 2025, pp. 1--8.

\bibitem{long2025surgical}
Y.~Long \emph{et~al.}, ``{Surgical embodied intelligence for generalized task autonomy in laparoscopic robot-assisted surgery},'' \emph{Science Robotics}, vol.~10, no. 104, p. eadt3093, 2025.

\bibitem{shi2025safety}
Y.~Shi \emph{et~al.}, ``{A Safety-Enhanced Multi-Modal Objectives Motion Fusion Method for Autonomous Retraction in Robotic Surgery},'' \emph{IEEE Transactions on Automation Science and Engineering}, vol.~22, pp. 15\,990--16\,000, 2025.

\bibitem{zbinden2026cosmos}
L.~Zbinden \emph{et~al.}, ``{Cosmos-Surg-DVRK: World Foundation Model-Based Automated Online Evaluation of Surgical Robot Policy Learning},'' \emph{IEEE Robotics and Automation Letters}, vol.~11, no.~5, pp. 5978--5985, 2026.

\bibitem{arusi2026bowel}
S.~Arusi \emph{et~al.}, ``{Bowel incision closure with a semi-automated Robot-assisted laser tissue soldering system},'' \emph{Scientific Reports}, vol.~16, no.~1, p. 2447, 2026.

\bibitem{mazza2026supervised}
L.~Mazza and A.~Rodriguez, ``{Supervised Mixture-of-Experts for Surgical Grasping and Retraction},'' in \emph{Robotics: Science and Systems XXII}, 2026.

\bibitem{busch2019objective}
C.~Busch, R.~Nakadate, M.~Uemura, S.~Obata, T.~Jimbo, and M.~Hashizume, ``{Objective assessment of robotic suturing skills with a new computerized system: A step forward in the training of robotic surgeons},'' \emph{Asian Journal of Endoscopic Surgery}, vol.~12, no.~4, pp. 388--395, 2019.

\bibitem{machaca2022ros}
S.~Machaca, Z.~Karachiwalla, N.~D. Riaziat, and J.~D. Brown, ``{Towards a ROS-based Modular Multi-Modality Haptic Feedback System for Robotic Minimally Invasive Surgery Training Assessments},'' in \emph{2022 International Symposium on Medical Robotics (ISMR)}, 2022, pp. 1--7.

\bibitem{mcgaghie2012translational}
W.~C. McGaghie, S.~B. Issenberg, E.~R. Cohen, J.~H. Barsuk, and D.~B. Wayne, ``{Translational Educational Research: A Necessity for Effective Health-Care Improvement},'' \emph{Chest}, vol. 142, no.~5, pp. 1097--1103, 2012.

\bibitem{mcculloch2009ideal}
P.~McCulloch \emph{et~al.}, ``No surgical innovation without evaluation: the {IDEAL} recommendations,'' \emph{The Lancet}, vol. 374, no. 9695, pp. 1105--1112, 2009.

\bibitem{soderstrom2015learning}
N.~C. Soderstrom and R.~A. Bjork, ``Learning versus performance: An integrative review,'' \emph{Perspectives on Psychological Science}, vol.~10, no.~2, pp. 176--199, 2015.

\bibitem{smith2014fundamentals}
R.~Smith, V.~Patel, and R.~Satava, ``Fundamentals of robotic surgery: A course of basic robotic surgery skills based upon a 14-society consensus template of outcomes measures and curriculum development,'' \emph{The International Journal of Medical Robotics and Computer Assisted Surgery}, vol.~10, no.~3, pp. 379--384, 2014.

\bibitem{colan2025collaboration}
J.~Colan, A.~Davila, Y.~Yamada, and Y.~Hasegawa, ``{Human-Robot Collaboration in Surgery: Advances and Challenges Towards Autonomous Surgical Assistants},'' in \emph{2025 34th IEEE International Conference on Robot and Human Interactive Communication (RO-MAN)}, 2025, pp. 1566--1572.

\bibitem{winstein1994guidance}
C.~J. Winstein, P.~S. Pohl, and R.~Lewthwaite, ``Effects of physical guidance and knowledge of results on motor learning: Support for the guidance hypothesis,'' \emph{Research Quarterly for Exercise and Sport}, vol.~65, no.~4, pp. 316--323, 1994.

\bibitem{fazzari2026reinforcement}
\BIBentryALTinterwordspacing
E.~Fazzari and C.~Stefanini, ``Deep reinforcement learning for surgical robotics with state and image information: A survey,'' Research Square preprint, 2026, version 1, posted January 23, 2026. [Online]. Available: \url{https://doi.org/10.21203/rs.3.rs-8621244/v1}
\BIBentrySTDinterwordspacing

\end{thebibliography}

\end{document}